%% file: main.tex
\documentclass[11pt,a4paper]{article}

\usepackage[T1]{fontenc}
\usepackage[utf8]{inputenc}
\usepackage{CJKutf8}
\usepackage{times}

\usepackage[margin=2.4cm,headheight=38pt,headsep=18pt,footskip=28pt]{geometry}
\usepackage{setspace}
\usepackage[table,dvipsnames]{xcolor}
\usepackage{colortbl}
\usepackage{graphicx}
\usepackage{booktabs}
\usepackage{array}
\usepackage{multirow}
\usepackage{tabularx}

\usepackage{amsmath,amssymb}

\definecolor{AMapBlue}{HTML}{48B8F0}
\definecolor{AMapDeepBlue}{HTML}{0877C9}
\definecolor{AMapSky}{HTML}{EAF8FF}
\definecolor{AMapLine}{HTML}{9EDBFA}
\definecolor{TextBlack}{HTML}{20242A}

\usepackage[numbers,sort&compress]{natbib}

\usepackage{enumitem}
\setlist{nosep,leftmargin=1.5em}
\usepackage{caption}
\usepackage{fancyhdr}
\usepackage{lastpage}
\usepackage[nobottomtitles]{titlesec}
\usepackage[most]{tcolorbox}
\usepackage{mdframed}
\usepackage[colorlinks=true,linkcolor=AMapDeepBlue,citecolor=AMapDeepBlue,urlcolor=AMapDeepBlue]{hyperref}

\newcommand{\reportname}{ABot-World-0.5}
\newcommand{\reportlogo}{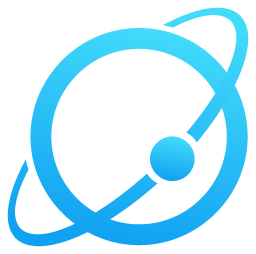}
\newcommand{\reportlogoheight}{18pt}

\newcommand{\orgname}{AMAP CV Lab \textbar{} Alibaba Group}
\newcommand{\reportcenter}[1]{\raisebox{\dimexpr(\depth-\height)/2\relax}{#1}}
\newlength{\reporttextbaselineoffset}
\newcommand{\reporttextalign}[1]{\raisebox{\reporttextbaselineoffset}{#1}}

\renewcommand{\headrulewidth}{1.2pt}
\renewcommand{\footrulewidth}{0.8pt}
\renewcommand{\headrule}{\hbox to\headwidth{\color{AMapBlue}\leaders\hrule height \headrulewidth\hfill}}
\renewcommand{\footrule}{\hbox to\headwidth{\color{AMapLine}\leaders\hrule height \footrulewidth\hfill}}

\titleformat{\section}
  {\Large\bfseries\color{AMapDeepBlue}}
  {\thesection}{0.75em}{}
  [\vspace{0.32em}{\color{AMapLine}\titlerule[0.6pt]}]
\titleformat{\subsection}
  {\large\bfseries\color{AMapDeepBlue}}
  {\thesubsection}{0.65em}{}
\titleformat{\subsubsection}
  {\normalsize\bfseries\color{AMapDeepBlue}}
  {\thesubsubsection}{0.55em}{}
\titlespacing*{\section}{0pt}{1.55em plus 0.25em minus 0.1em}{0.95em}
\titlespacing*{\subsection}{0pt}{1.25em plus 0.2em minus 0.1em}{0.55em}
\titlespacing*{\subsubsection}{0pt}{1.05em plus 0.15em minus 0.08em}{0.45em}
\newcommand{\team}[2]{%
  \vspace{0.4em}
  \noindent
  \textbf{#1:} #2\par
}
\newcommand{\lead}{\textsuperscript{\ensuremath{\dagger}}}
\newcommand{\leadfootnotemark}{%
  \begingroup
  \hypersetup{linkcolor=TextBlack}%
  \renewcommand{\thefootnote}{\ensuremath{\dagger}}%
  \footnotemark
  \endgroup
}
\newtcolorbox{abstractbox}{
  enhanced,
  breakable,
  colback=AMapSky,
  colframe=AMapBlue,
  coltitle=white,
  colbacktitle=AMapBlue,
  title=Abstract,
  fonttitle=\Large\bfseries,
  halign title=center,
  toptitle=5pt,
  bottomtitle=5pt,
  fontupper=\large,
  boxrule=0.8pt,
  arc=1.5mm,
  left=12pt,
  right=12pt,
  top=10pt,
  bottom=10pt,
  before skip=1.2em,
  after skip=1.4em
}

\newmdenv[
  backgroundcolor=gray!8,
  linewidth=0pt,
  innerleftmargin=10pt,
  innerrightmargin=10pt,
  innertopmargin=5pt,
  innerbottommargin=5pt,
  skipabove=5pt,
  skipbelow=5pt
]{cnblock}

\definecolor{DimAction}{HTML}{0877C9}
\definecolor{DimVisual}{HTML}{2E9E5B}
\definecolor{DimPhysics}{HTML}{E07B00}
\definecolor{DimMemory}{HTML}{8E44AD}

\begin{document}
\thispagestyle{fancy}

\begin{center}
  % \vspace*{0.1em}
  {\bfseries\color{AMapDeepBlue}\LARGE ABot-World-0.5: Reliable Physical Intelligence via Scaling}

  \vspace{0.2em}
  {\large ABot-World Team}

  \vspace{-0.1em}
  {\small\color{TextBlack!65}December 2026}
\end{center}

\vspace{-1em}

\input{sections/intro}

\input{sections/method}
\input{sections/evaluation}

\bibliographystyle{unsrt}
\bibliography{references}

\end{document}

%% file: sections/intro.tex
\begin{abstractbox}
The next frontier for interactive world models is not visual realism, but worlds whose physical consequences can be relied upon---governed by an unbroken \textit{Chain of Causation} (CoC) in which every action alters scene state and shapes what follows. 
We present \textit{ABot-World-0.5}, pairing Iris-5B for action-conditioned video with Halo-30B for native audiovisual generation, to establish how physical intelligence scales with interaction data and model capacity. 
Scaling from 150K to 1.2M samples more than doubles physical reliability for both models, lifting previously near-failing dynamics such as gravity into consistent behavior. 
At 1.2M, data alone brings both models together on local contact, whereas multi-agent reactions and long-term memory plateau at 5B and are unlocked by Halo-30B, which also surpasses Iris-5B's 1.2M score with 37.5\% less data. 
Sustaining this scaling requires a closed-loop stack across data, training, and live interaction: \textit{PhysTracer} curates temporally annotated causal events, EventAlign binds local prompts to audiovisual latents across shared context, and physics-guided recursive self-improvement turns rollout failures into targeted training data. 
At inference, few-step causal distillation and \textit{FantasyDecoder} stream Halo at 720p and 24~FPS with synchronized audio, while \textit{FantasyEvo} refines offline prompt harnesses for single-pass live steering. 
Together, these advances chart a full-stack path toward \textit{Reliable Physical Intelligence} in worlds where users can anticipate the effects of every action.\\[0.3em]
Project Page: \href{https://amap-cvlab.github.io/ABot-World}{https://amap-cvlab.github.io/ABot-World}
\end{abstractbox}

% \noindent\begin{minipage}{\linewidth}
%   \centering
%   \captionsetup{type=figure}
%   \includegraphics[width=\linewidth,trim={0bp 15bp 0bp 15bp},clip]{Figs/abot-world-0.5.pdf}
%   % \caption{\textbf{Interactive world generation with ABot-World-0.5.} We scale physical interaction data and combine framewise controls with time-aligned event prompts to model the consequences of user actions, with Halo generating synchronized video and audio.}
%   % \caption{\textbf{\textit{ABot-World-0.5}} generates interactive worlds with realistic physical feedback, synchronized video and audio, and real-time reshaping through natural language.}
%   \caption{\textbf{Interactive world generation with \textit{ABot-World-0.5}.}}

%   \label{fig:model-teaser}
% \end{minipage}\par

\begin{figure}[htbp] % h=here, t=top, b=bottom, p=page of floats
    \centering % 使图片居中
    % 插入图片，宽度设为文本宽度的 80%
    \includegraphics[width=\linewidth,trim={0bp 8bp 0bp 8bp},clip]{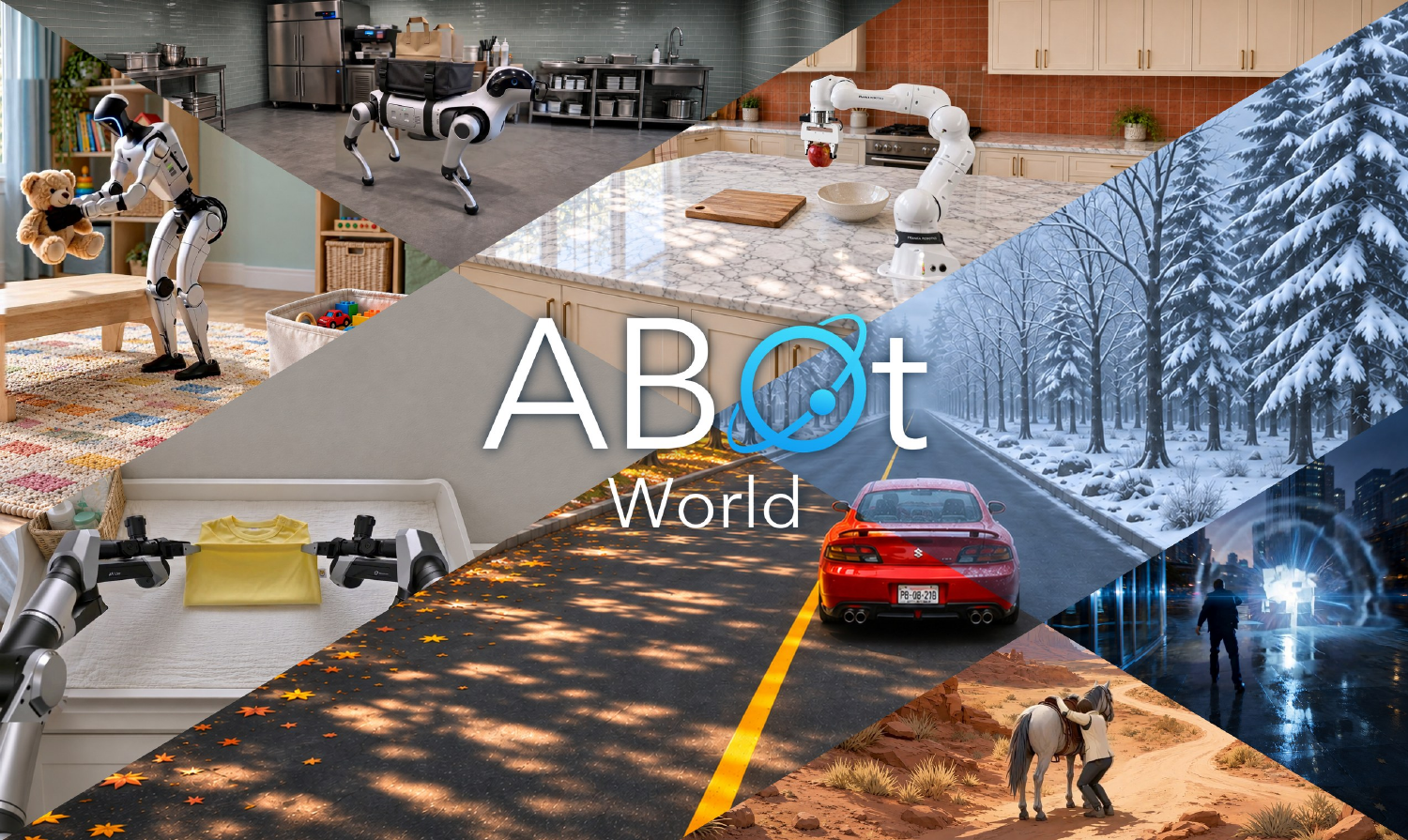}
    \caption{\textbf{Interactive world generation with \textit{ABot-World-0.5}.}}
    \label{fig:model-teaser} % 图片标签，用于文中引用
\end{figure}

\section{Introduction}
\label{sec:introduction}

Video generation models~\cite{openai2024sora,kong2024hunyuanvideo,wan2025wan} can turn a written description or a reference image into a scene in which people, objects, and the camera move. Recent models~\cite{polyak2024moviegen,seedance2026seedance2,minimax2026h3} can also synthesize the sounds that accompany those movements.
Interactive world models~\cite{bruce2024genie,valevski2025gamengen,google2025genie3,sun2025worldplay} extend video generation by conditioning each new observation on the user's latest action and the history of the scene.
% A player can explore different routes through a generated environment, and a robot policy could practice adjusting its grasp when an object slips~\cite{gao2026dreamdojo}. Both applications depend on the model carrying the consequences of one action into the next.
For example, a player can explore different routes through a generated environment, an autonomous driving planner can rehearse lane changes as surrounding traffic responds~\cite{jiang2026waymoworld}, and a robot policy can practice adjusting its grasp when an object slips~\cite{gao2026dreamdojo}. Such applications depend on the model carrying the consequences of one action into the next.

Recent systems give users increasingly precise control over where they look and what happens there. Matrix-Game~3.0~\cite{wang2026matrixgame3} retrieves past views using camera pose to support revisits, and Atlas~\cite{worldlabs2026atlas} reconstructs scenes from images and renders them along a specified camera path.
HappyOyster~\cite{alibaba2026happyoyster} lets users explore a scene or direct its characters, and LingBot-World~2.0~\cite{gao2026infiniteworlds} lets them trigger events during navigation. Yet the LingBot-World authors report that characters can pass through objects on contact.
Genie~4~\cite{hadsell2026genie4} supports live steering with native audio. In one demonstration, a falling marble bust splits a watermelon, then tips and slowly rights itself, though it is unclear what restores its balance.
An audiovisual world model must follow the fall under gravity, synchronize the impact sound with contact, and track where the pieces settle. Their final positions determine which pieces the user can reach next. We call this sequence, in which one physical outcome sets the conditions for the next event, a \textit{Chain of Causation}.

We introduce \textit{ABot-World-0.5} to model these causal chains by scaling physical interaction data and model capacity together. We expand both the volume of training video and the range of materials, contacts, and outcomes it covers. We scale from Iris-5B, which generates action-conditioned video, to Halo-30B, which generates synchronized video and audio with a single diffusion transformer.
Users can steer motion continuously and introduce events through language. Across navigation and manipulation, the models capture how contact changes an object's motion, how surfaces respond to a passing character, and how those changes persist as interaction continues (Figure~\ref{fig:model-teaser}).

As we scale the video corpus, we select clips that preserve a complete \textit{Chain of Causation} (CoC). Our data pipeline, \textit{PhysTracer}, retains footage of the initial scene, the action and its physical consequences, and the resulting state from which the next interaction begins. We coordinate the construction of character reference images, global scene prompts, and local event prompts to connect the characters and setting shared across a clip with the actions and physical outcomes observed in each annotated interval.
During training, \textit{Event-Aligned Conditioning} (EventAlign) uses these intervals to align each local prompt with the corresponding video latents and audio latents. An attention mask keeps the prompt specific to its event while allowing the teacher to attend to the surrounding footage and learn how one event shapes the next.

Once the model has trained on these aligned events, its own rollouts help determine which interactions to add to the corpus next. If a character wades into water and the surface stays still, the model has followed the movement command but missed its physical consequence. In our \textit{physics-guided recursive self-improvement} (RSI) loop, an agent uses recurring failures of this kind to guide clip selection. For the wading example, it seeks footage that shows both the foot entering the water and the ripples that follow, and samples it alongside the existing data. After retraining, the agent checks which responses improved and which regressed, then uses those results to refine its selection rules for the next round.

During live interaction, the model must show the consequences of each action in time to guide the user's next move and carry the resulting scene state into its next prediction.
Starting from bidirectional teachers, we train causal students to predict the next chunk from current controls and recorded histories, then use ODE distillation to reduce the denoising steps per chunk and LongForcing~\cite{zhu2026longforcing} to limit drift on longer, self-generated rollouts.
At inference, the generator reuses cached attention states from recent chunks, while \textit{FantasyDecoder} decodes each new chunk as it arrives, reusing features from the preceding chunk and refining video features on a compact grid before upsampling to full resolution.
Our system streams synchronized video and audio at 720p and 24~FPS.
% To translate brief, scene-grounded user instructions into structured text conditions without breaking this real-time budget, we adopt our \textit{FantasyEvo}~\cite{fantasyevo2026} framework to learn a dedicated \textit{self-evolving prompt harness} for each model variant. Refined offline from the model's own rollout feedback and frozen for live interaction, the harness guides a prompt-writing agent in a single pass to write time-localized event prompts and maintain scene context in a form the world model reliably renders.
To translate brief, scene-grounded user instructions into structured text conditions without test-time rollout-and-revision loops, we adopt our \textit{FantasyEvo}~\cite{fantasyevo2026} framework to learn a dedicated \textit{self-evolving prompt harness} for each model variant. Refined offline from the model's own rollout feedback and frozen for live interaction, the harness guides a prompt-writing agent in a single pass to write time-localized event prompts and maintain scene context in a form the world model reliably renders.

With \textit{ABot-World-0.5}, we scaled interaction data and model capacity to capture the \textit{Chain of Causation} in interactive worlds. \textit{PhysTracer} selects clips that show an action, its physical outcome, and the state it leaves for the next interaction. By keeping the surrounding events in view, EventAlign helps the model learn how an action's outcome depends on what came before and shapes what can happen next. Physics-guided RSI targets outcomes the model repeatedly misses, and self-evolving prompt harnesses turn concise live requests into the event descriptions each model expects. In our rollouts, a net bends on contact and footprints remain after a character crosses the sand. A language prompt can also bring a car into the scene for the character to enter and drive.
As the interaction corpus grew, both Iris-5B and Halo-30B improved substantially on our held-out benchmark of physical and causal consistency. Halo also achieved the highest overall and physical plausibility scores in our WBench Navigation comparison~\cite{wbench2026leaderboard}.
Our goal is to build a world in which the changes caused by one action persist and shape the actions that follow. We call this capability \emph{Reliable Physical Intelligence}.

\section{Related Work}
\label{sec:related-work}

\textbf{Interactive video world models.}
LingBot-World 2.0~\cite{gao2026infiniteworlds} combines continuous navigation with text-triggered events, and Cosmos Sim~\cite{nvidia2026cosmossim} adapts a shared backbone for streaming robot manipulation, spatially controlled generation, and multiview driving.
Genie 4~\cite{hadsell2026genie4} supports live language steering with native audio, while EchoWM~\cite{zhang2026echowm} generates synchronized video and sound in response to navigation controls.
WorldPlay~\cite{sun2025worldplay} reconstructs geometric context from past observations to support scene revisits.
DAO/JING (XGEN-Jing)~\cite{xgenteam2026jing} and Matrix-Game 4.0~\cite{zhang2026matrixgame4} maintain explicit state in executable engines and use learned generators to render observations.
\textit{ABot-World-0.5} learns how actions change the scene from temporally annotated recordings of physical interactions.

\textbf{Temporal control of actions and events.}
Astronex-World~\cite{zhou2026astronex} combines frame-aligned camera trajectories and continuous actions with text events inserted at specified points in a rollout.
H3-World~\cite{chen2026h3world} routes character and camera instructions to their corresponding video latents, and Hy-Nomas~\cite{chen2026hynomas} confines action text to its annotated time window while preserving descriptive context across segments.
EventAlign aligns local prompts with latent positions using event intervals from game-engine logs or internet video annotations.
Halo enforces this alignment with an attention mask on a shared audiovisual timeline and controls basic motion through a separate framewise pathway.

\textbf{Physical supervision and evaluation.}
SolarWM~\cite{huang2026solarwm} unifies camera geometry and annotations across heterogeneous video sources.
For physical dynamics, StrucPhysVideo~\cite{ma2026strucphysvideo} describes contacts, deformations, and state changes in structured captions, and PhyS~\cite{zhao2026phys} adapts a bidirectional teacher using annotated real interactions before causal distillation.
World Models' Last Exam in Physics~\cite{gao2026lastexam} measures observable physical relationships in controlled tasks, and What-If World~\cite{cai2026whatif} tests whether two rollouts differ as expected under paired interventions.
We scale video volume, scene diversity, and physical event coverage together and adapt WBench's~\cite{ying2026wbench} causal fidelity rubric to evaluate specific physical responses on held-out scenes.

\textbf{Recursive self-improvement and adaptive training data.}
ABot-ER~\cite{ding2026aboter} uses capability-level evaluations to revise supervision and sampling across training rounds.
In video generation, Physis-Lang~\cite{lu2026physislang} turns model failures into queries for retrieving examples of underrepresented interactions, and PhysLoop~\cite{chen2026physloop} uses LLM-guided simulation and verification to construct physically grounded training clips.
Our RSI loop diagnoses physical failures in action-conditioned rollouts and uses those diagnoses to retrieve or collect targeted clips and adjust the training mixture before retraining.

\textbf{Causal distillation for streaming generation.}
CausVid~\cite{yin2025causvid} distills a bidirectional video diffusion model into a few-step autoregressive generator, and Self Forcing~\cite{huang2025selfforcing} trains on the student's own rollouts to reduce exposure bias.
Causal Forcing~\cite{zhu2026causalforcing} uses a causal teacher for ODE initialization, while Context Forcing~\cite{chen2026contextforcing} gives the teacher a longer context during distillation.
OmniForcing~\cite{su2026omniforcing} extends autoregressive distillation to synchronized audio and video using asymmetric block-causal attention.
Halo follows the teacher-forcing~\cite{williams1989learning}, ODE distillation~\cite{liu2022flow}, and LongForcing~\cite{zhu2026longforcing} stages of ABot-World-0~\cite{abotworld0report}, applying long-rollout supervision to time-aligned audiovisual chunks generated in response to controls.

\section{Scaling Data for Physical Intelligence}
\label{sec:data}

\subsection{Data Overview and Sources}
\label{sec:data-sources}

We scale the \textit{ABot-World-0.5} training corpus by increasing the volume of usable video and broadening the range of scenes and physical events it covers. We assemble the corpus through Phys AI Data, which AMAP introduced as the industry's first one-stop spatial data platform for physical AI training and applications. The corpus draws on recordings from real robots, internet video, simulation data, synthetic data, and gameplay recordings.

Each source contributes different observations of physical behavior. Recordings from real robots show how objects respond to contact during manipulation. Internet video broadens coverage of everyday interactions and dynamic scenes, from people using household objects in first-person footage to vehicles and pedestrians moving through shared spaces. Simulation and synthetic data help cover scenes and interaction conditions that are difficult to capture on demand. Gameplay recordings contribute targeted interaction sequences with synchronized controls and event logs.

\begin{figure}[tbp]
  \centering
  \includegraphics[width=\textwidth]{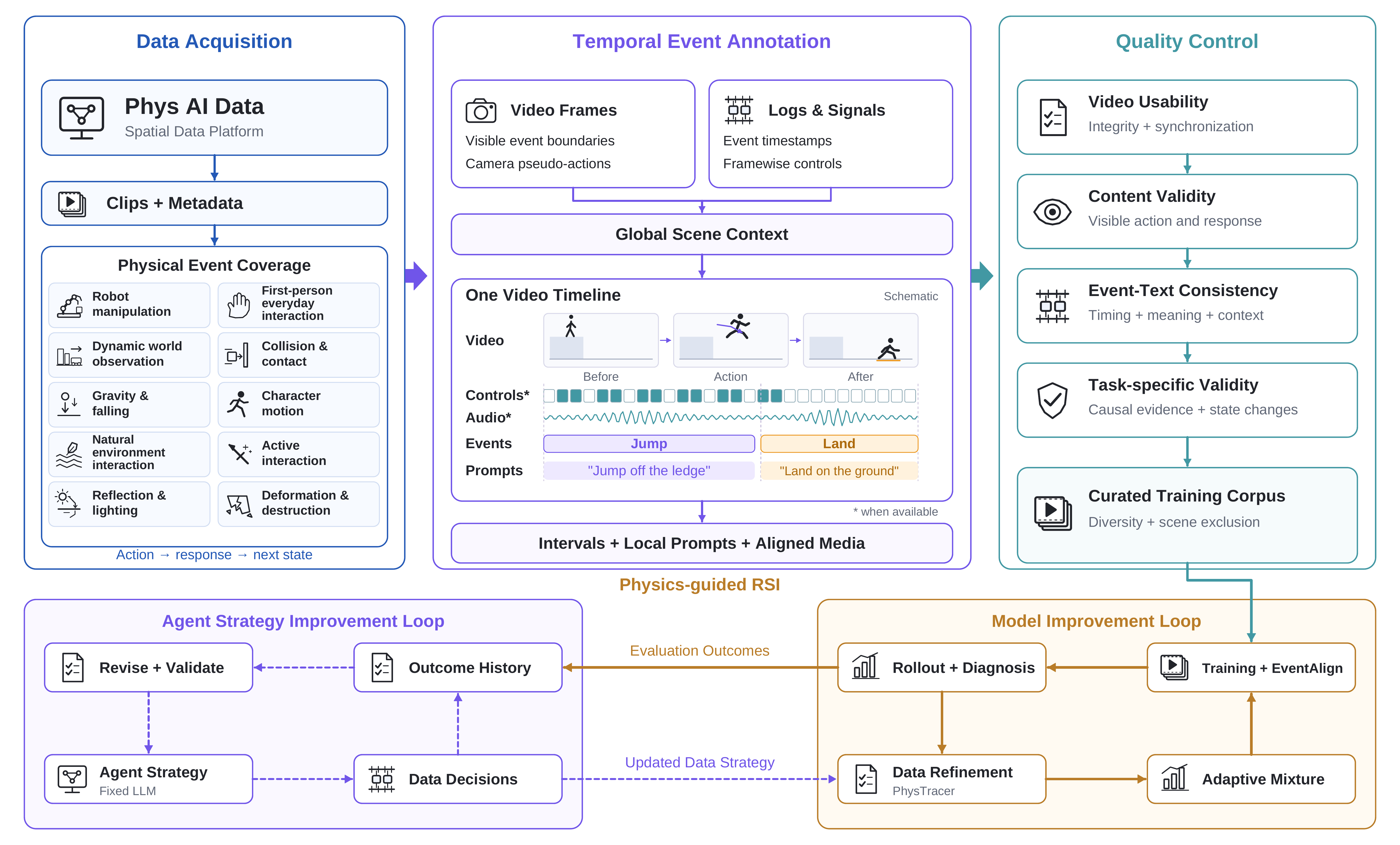}
\caption{\textbf{\textit{PhysTracer} data construction with physics-guided RSI.} Phys AI Data provides clips and metadata spanning the physical event categories shown. \textit{PhysTracer} aligns local prompts and available controls and audio on the video timeline before quality checks. Two adjacent RSI loops couple model improvement with agent-strategy improvement: evaluation outcomes enter the agent's history, and updated data strategies guide \textit{PhysTracer} refinement and adaptive training mixtures. The agent language model remains fixed.}
  \label{fig:data-pipeline}
\end{figure}

We introduce \textit{PhysTracer}, our multi-source pipeline for building the \textit{ABot-World-0.5} training corpus (Figure~\ref{fig:data-pipeline}). It collects and selects clips with enough temporal context to interpret physical events and their observable consequences (Section~\ref{sec:physical-data-collection}). It marks event intervals, describes each event with a local prompt, and synchronizes available controls and audio with the video timeline (Section~\ref{sec:temporal-annotation}). Before clips enter the training corpus, the pipeline checks video usability, event visibility, and annotation consistency (Section~\ref{sec:data-quality}).

\subsection{Physical Interaction Data Collection}
\label{sec:physical-data-collection}

We select clips that provide enough temporal context to interpret the event. For an interaction, the sequence should show the initial scene state, the action, and the response that follows. We retain later frames when they show whether a change persists, such as a footprint remaining visible after the foot lifts. Observations of dynamic scenes should provide enough context to interpret changes in motion or visibility.

\begin{figure}[!tb]
  \centering
  \includegraphics[width=\linewidth]{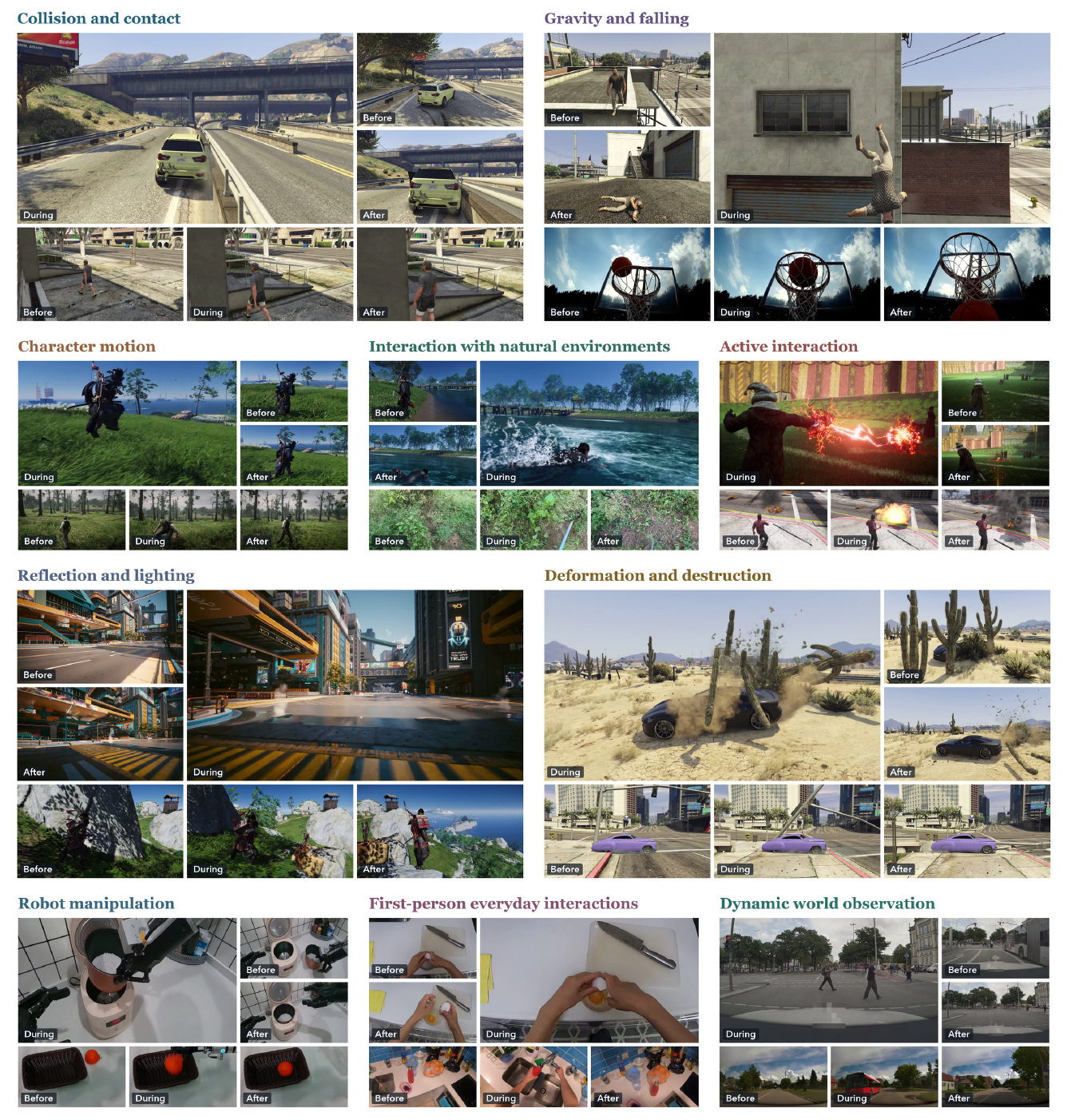}
  \caption{\textbf{Physical event gallery.} Our training corpus spans diverse physical behaviors, scenes, and viewpoints, drawing on gameplay, real-world recordings, simulation, and synthetic data.}
  \label{fig:physical-event-gallery}
\end{figure}

We organize the resulting clips by the physical behavior they show. A single clip can belong to multiple categories. For instance, placing an object involves manipulation and contact with a supporting surface and can show motion after release. Figure~\ref{fig:physical-event-gallery} illustrates selected categories.

\begingroup
\clubpenalty=10000
\widowpenalty=10000
\textbf{Robot manipulation.} Recordings show robots grasping, lifting, and placing objects. We track where the gripper contacts the object and what happens after release, such as whether the object stays in place, shifts, or tips.

\textbf{First-person everyday interactions.} First-person footage shows people picking up, using, and putting down everyday objects. We track how hand movements change an object's position or state.

\textbf{Dynamic world observation.} Clips show vehicles, pedestrians, and elements of the surrounding environment moving relative to one another and to the observer. We track changes in visibility as scene elements enter or leave the field of view or become occluded.

\textbf{Collision and contact.} Clips show characters, vehicles, and other objects making contact with scene geometry, including characters blocked by walls or obstacles and vehicles colliding. They capture spatial boundaries, the moment of contact, and subsequent motion.

\textbf{Gravity and falling.} Clips follow characters or objects as they lose support, move through the air, and contact the ground or another surface. Examples include jumping off elevated platforms, falling from ledges, and landing. Varying the starting height, scene geometry, and body pose exposes the relationship between support, aerial motion, and the landing state.

\textbf{Character motion.} Clips cover basic locomotion, crouching, running, jumping, rolling, and transitions between actions. They show how posture, direction, speed, and ground contact change over the course of a movement as the character adapts to terrain and nearby geometry.

\textbf{Interaction with natural environments.} We capture how characters disturb water, vegetation, fallen leaves, and the ground surface, as well as dynamics driven by environmental forces such as wind. Examples include ripples while wading, vegetation moving as a character passes, and tracks left in snow or sand. For persistent effects, clips also show how the environment evolves after the trace is formed.

\textbf{Active interaction.} Clips show actions directed at objects, parts of the environment, or other actors. We capture the initiating action, the target, and its visible response. Sequences with several participants can also show how one response leads to the next event.

\textbf{Reflection and lighting.} Clips capture reflections in mirrors and water, shadows, and changes in appearance as the subject or viewpoint moves. They show how reflections and shadows depend on the position of subjects, reflective surfaces, light sources, and the observer.

\textbf{Deformation and destruction.} Clips show objects bending, breaking, or fragmenting under impact or compression. They capture where the force is applied, how the object and any fragments move, and how the altered state persists.
\par
\endgroup

\subsection{Temporal Event Annotation}
\label{sec:temporal-annotation}

For each annotated interaction, we retain enough video context to show the scene state before the event, the action and physical response as they unfold, and the state that results. These transitions form a \textit{Chain of Causation} (CoC) when the outcome of one event sets the conditions for the next. For example, a jump takes a character from standing on a ledge to being airborne, setting up the subsequent descent and landing on lower ground.

For each clip, we write a global prompt describing the visual style, scene layout, and principal subjects. We mark each event's start and end on the source video timeline and write a local prompt for that interval. The local prompt describes the action or motion, identifies its target when applicable, and records any visible physical response in the order it unfolds. These annotation conventions provide the initial rules for the inference-time prompt harness described in Section~\ref{sec:promptharness}. We synchronize available framewise controls and audio with the video. Figure~\ref{fig:data-pipeline} illustrates how event intervals, local prompts, and available controls are aligned on the video timeline.

\textbf{Annotation from video frames.} For real-robot recordings, internet videos, and synthetic clips, we locate event boundaries from visible changes in contact, motion, object state, or visibility. When available, synchronized robot signals help locate events in robot recordings, and generation prompts or scripts help locate events in synthetic clips. For internet videos, we also estimate a six-degree-of-freedom camera trajectory for each shot and derive framewise camera-action pseudo-labels by thresholding relative pose changes between adjacent frames in camera coordinates.

\textbf{Annotation with engine logs.} Gameplay engine logs provide event intervals and framewise controls. In simulation, timestamped actions or state changes provide candidate event boundaries, which we check against the rendered frames. When timing metadata are unavailable, we locate event boundaries directly in the rendered footage.

Before training, we verify that the annotated intervals and local prompts match the footage. EventAlign uses these intervals to align each prompt with its corresponding video latents and audio latents on the same timeline. The bidirectional teacher can attend to the surrounding media across event boundaries. Across diverse annotated sequences, this combination of local event conditioning and shared context supports learning how physical responses depend on the preceding scene state and how the resulting changes shape later interactions.

\subsection{Quality Control and Event Validity}
\label{sec:data-quality}

We screen clips for video usability, content validity, and annotation consistency. For complex actions and physical interactions, reviewers also consider the capture task and check that the clip shows the target action and its consequences.

\textbf{Video usability.} We check that clips decode correctly, frame sequences are complete, and resolution and duration meet processing requirements. When clips have associated control streams or event logs, we verify that those records are synchronized with the video before aligning the prompts.

\textbf{Content validity.} We flag recording failures, anomalous cuts, and visible rendering errors. For interaction clips, we check that the actor, target, and key response are visible. An event marker provides limited supervision if the interaction is occluded or occurs off-screen.

\textbf{Event--text consistency.} We verify that annotated intervals match the timing of the events and that each prompt describes the visible behavior and its outcome. We check for timing offsets, missing context, and mismatches between prompts and actions. For sequential events, we also check that adjacent descriptions agree with the state transitions shown in the clip.

\textbf{Task-specific validity.} We check for the evidence needed to interpret each event. A placement clip should show where the object is released and what happens to it afterward. A collision clip should show contact and the resulting change in motion. For dynamic observations, we check that the sequence provides enough context to interpret changes in relative motion or visibility.

Clips that pass these checks enter the curated training corpus alongside their source, task-category, and quality metadata, supporting balanced sampling and subsequent corpus refinement.

%% file: sections/method.tex
\section{World Modeling for Physical Intelligence}
\label{sec:method}

\subsection{Task Definition and Overview}

\textit{ABot-World-0.5} comprises two variants. Iris builds on Wan2.2-5B TI2V~\cite{wan2025wan22repo, ni2026gad} for action-conditioned video generation. Halo follows Iris's overall design, scaling up the diffusion transformer (DiT) backbone and jointly modeling video and audio within a single DiT to produce synchronized audiovisual output. We use Halo to describe the framework.

Given an initial frame or a history of video and audio, control signals, a global scene description, and time-localized event prompts, the model predicts how characters move, how the environment changes, and how interactions unfold. Character reference images provide additional appearance cues, and framewise controls specify basic actions.

The bidirectional teacher learns physical and audiovisual dynamics from the interaction corpus (Section~\ref{sec:teacher}). EventAlign aligns local event prompts with their corresponding video and audio latent intervals, specifying when special actions, vehicle transitions, combat, and character abilities should occur (Section~\ref{sec:taec}). We refine the training corpus through a physics-guided RSI loop that uses capability-level evaluations to guide data selection (Section~\ref{sec:rsi}). Progressive distillation adapts the teacher into a few-step causal student that generates one audiovisual latent chunk at a time, conditioned on the current controls and previously generated chunks (Section~\ref{sec:distillation}). During streaming inference, each new chunk updates the student's generation history for subsequent interactions. As the chunk becomes available, \textit{FantasyDecoder} reconstructs the corresponding video frames and audio waveform samples using a bounded decoder cache. The deployment runtime caches generation history and reduces repeated computation and data movement to support low-latency interaction (Section~\ref{sec:deployment}). 
Finally, to bridge brief, scene-grounded user instructions and the structured scene and event descriptions expected by each model variant during live interaction, we adopt our \textit{FantasyEvo} framework~\cite{fantasyevo2026} to evolve a model-specific prompt harness offline from rollout feedback and apply the frozen harness at inference (Section~\ref{sec:promptharness}).

\begin{figure}[tbp]
  \centering
  \includegraphics[width=\linewidth]{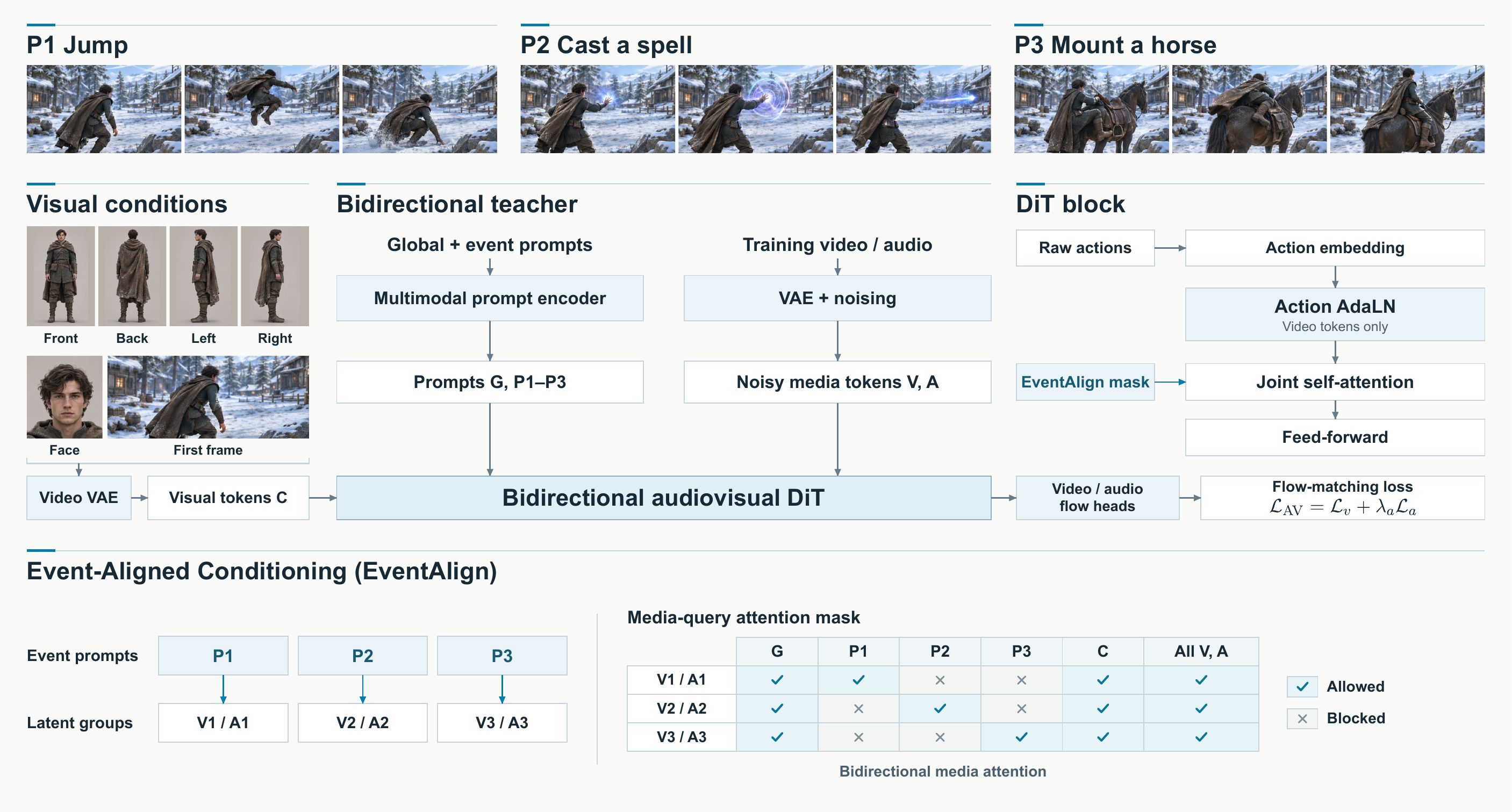}
  \caption{\textbf{Halo's bidirectional audiovisual teacher.}
  In the illustrative sequence, the events of jumping, casting a spell, and mounting a horse are associated with prompts P1--P3 and corresponding latent groups. The teacher jointly processes noisy video and audio tokens, global and local prompts, and visual conditions. Action AdaLN modulates video tokens, while separate flow heads predict video and audio updates. The EventAlign mask restricts direct access to local event prompts while preserving access to the global description, visual conditions, and bidirectional media context.}
  \label{fig:model-architecture}
\end{figure}

\subsection{Bidirectional Teacher Training}
\label{sec:teacher}

The Halo teacher generates a complete audiovisual clip conditioned on the initial frame, character reference images, framewise controls, the global scene description, and time-localized event prompts (Figure~\ref{fig:model-architecture}). It learns character behavior, environmental responses, and the associated changes in sound from paired video and audio.

\textbf{Joint video and audio modeling.}
Separate variational autoencoders (VAEs) encode video and audio into latents. The joint DiT processes these latents alongside text and visual reference conditions. Tokens from the two modalities exchange information through shared attention, and separate output heads predict their flow velocities. The teacher uses bidirectional attention across the full clip to learn how movement, physical contact, and sound relate. At generation time, the respective VAE decoders recover synchronized frames and audio.

\textbf{Condition injection.}
An action encoder converts framewise controls into temporally ordered features~\cite{zhu2026onela}. An action-conditioned adaptive layer normalization (AdaLN) branch in each DiT block maps those features to scale and shift parameters that modulate the normalized video features before attention. Audio features interact with video features through shared attention. EventAlign associates each local prompt with the video and audio tokens for the same event interval, providing a shared semantic condition for the action and its audiovisual response.

\textbf{Training objective.}
We add noise to video and audio latents separately and jointly optimize a flow-matching objective~\cite{lipman2022flow},
\begin{align}
  \mathcal{L}_{\mathrm{AV}} &= \mathcal{L}_{v} + \lambda_a \mathcal{L}_{a}, \\
  \mathcal{L}_m &= \mathbb{E}\!\left[
    w_m(t_m)
    \left\|\hat{\mathbf{u}}_m - (\boldsymbol{\epsilon}_m - \mathbf{z}_0^m)\right\|_2^2
  \right], \qquad m\in\{v,a\}.
\end{align}
Here \(v\) and \(a\) denote video and audio, \(\mathbf{z}_0^m\) is the clean latent, \(\boldsymbol{\epsilon}_m\) is the corresponding noise, \(\hat{\mathbf{u}}_m\) is the conditional flow velocity predicted by the joint model, \(w_m(t_m)\) is the timestep weight, and \(\lambda_a\) weights audio supervision. In the paired training data, visual changes and their associated sounds jointly supervise interactions such as landings, collisions, and attacks.

\subsection{Event-Aligned Conditioning}
\label{sec:taec}

Continuous interaction can span several distinct events, such as entering a vehicle, driving, and getting out. EventAlign associates local prompts with the video and audio latents for their respective events and uses an attention mask to enforce those associations.

\textbf{Text conditions.}
We encode the global scene description and each local event prompt separately and retain their token ranges. The global description supplies information about the characters and environment that can be shared across event intervals. Each local prompt describes the actions and interactions within its own interval.

\textbf{Event-to-latent alignment.}
We express all event intervals on the source video timeline and map both latent modalities to that timeline. Each video latent frame covers the group of source frames defined by the encoder's temporal grouping. Its spatial tokens share this assignment. We map audio latents by their temporal stride. If a latent spans an event boundary, we assign it to the event with the greatest temporal overlap; latents outside all annotated event intervals receive no local prompt (\(k(i)=\varnothing\)). For a latent interval \(I_i\) and event intervals \(E_k\), the assignment is
\begin{equation}
  k(i) =
  \begin{cases}
    \arg\max_k \left|I_i \cap E_k\right|, & \max_k \left|I_i \cap E_k\right| > 0, \\
    \varnothing, & \text{otherwise},
  \end{cases}
  \label{eq:event-assignment}
\end{equation}
where \(\lvert\cdot\rvert\) denotes duration. We apply the rule separately to video and audio latents so that both modalities receive prompts from the same timeline despite their different temporal resolutions.

\textbf{Event attention mask.}
Let \(P_k\) be the set of token positions for the local prompt of event \(k\), with \(P_\varnothing = \varnothing\). For any local event-text key \(j \in \bigcup_k P_k\), the additive attention mask from video or audio query \(i\) is
\begin{equation}
  M^{\mathrm{event}}_{ij} =
  \begin{cases}
    0, & j \in P_{k(i)}, \\
    -\infty, & j \notin P_{k(i)}.
  \end{cases}
  \label{eq:event-mask}
\end{equation}
Adding this mask to the attention logits gives each video or audio token direct access to its assigned event prompt when an event is active and blocks all other local prompts (including all local prompts when \(k(i)=\varnothing\)). Tokens retain access to the global scene description, visual references, and shared media context. The bidirectional teacher can therefore attend across time and modalities to model state transitions and audiovisual continuity. For example, the intervals for entering a vehicle, driving, and getting out each read their own prompt while sharing the same character, scene, and audiovisual context.

\subsection{Physics-guided Recursive Self-Improvement}
\label{sec:rsi}

We introduce a physics-guided recursive self-improvement (RSI) framework that progressively improves both the training data distribution and the agent's strategy for constructing it. Rather than relying on uniform data scaling, RSI uses model-generated rollouts to identify underperforming physical capabilities, makes targeted data interventions, and measures their effects after model updates. The resulting intervention history further informs how the agent diagnoses failures, selects training examples, and allocates data in subsequent rounds. This forms two connected feedback loops: model improvement through data adaptation, and agent strategy improvement through accumulated experience, motivated by feedback-driven data selection~\cite{khan2025dataenvgym} and reflective optimization~\cite{agrawal2026gepa}.

\textbf{Physics-based capability diagnosis.}
At iteration $t$, the world model $M_t$ generates action-conditioned rollouts under predefined scene, control, and event conditions. Following the physics evaluation protocol in Section~\ref{sec:physics-benchmark}, we assess five dimensions: \emph{collision}, \emph{gravity}, \emph{NPC contact}, \emph{surface interaction}, and \emph{long-term memory}. These dimensions capture, respectively, plausible object contact and displacement, falling and landing behavior, character interactions and reactions, material-dependent responses, and persistence of physical scene states across occlusion or revisits. The evaluation agent examines temporally sampled frames and produces overall and dimension-specific judgments. We distinguish failures to execute the requested action from failures in its physical consequences, and group recurrent errors by capability and relevant event or scene conditions. For each diagnostic group $g$, we summarize normalized dimension-specific evaluation scores as
\begin{equation}
 s_t(g)=\frac{1}{|\mathcal V_g|}\sum_{i\in\mathcal V_g}r_t(i,g),
 \qquad e_t(g)=1-s_t(g),
 \label{eq:rsi-deficit}
\end{equation}
where $\mathcal V_g$ denotes applicable diagnostic cases and $r_t(i,g)\in[0,1]$ is the normalized score. The deficit $e_t(g)$ indicates which conditions require further attention. Evaluation conditions and scoring criteria are kept consistent across rounds.

\textbf{Diagnosis-guided data intervention.}
Given the capability deficits and representative failure rollouts, the RSI agent identifies the missing supervision needed to correct each failure. Its decisions concern three recurring issues: insufficient event coverage, inaccurate event timing or annotations, and missing temporal context for observing physical consequences. It first retrieves suitable clips from the existing corpus and acquires additional game recordings or internet videos when necessary. Selection is based on observable causal evidence rather than broad scene tags: collision clips should include contact and the resulting response; surface interactions should capture footprints, tracks, splashes, or ripples; and long-term-memory examples should preserve both the earlier physical state and its later observation. Accepted data undergo the corpus quality checks and scene-level exclusion rules, with diversity controls to avoid redundant examples.

\textbf{Adaptive training distribution.}
The agent combines targeted supervision with the original data distribution to improve weak capabilities without sacrificing general coverage. Let $\mathcal D_{t,g}$ contain the accepted examples for group $g$. We define
\begin{equation}
\begin{aligned}
 \pi_t(g)&=\frac{\exp(e_t(g)/\tau_t)}
 {\sum_{h\in\mathcal G_t^+}\exp(e_t(h)/\tau_t)},\\
 P_t&=(1-\lambda_t)P_{\mathrm{base}}
 +\lambda_t\sum_{g\in\mathcal G_t^+}
 \pi_t(g)\,\operatorname{Uniform}(\mathcal D_{t,g}),
\end{aligned}
\label{eq:rsi-mixture}
\end{equation}
where $\mathcal G_t^+$ includes groups with accepted data, $\tau_t$ controls the concentration on weaker capabilities, and $\lambda_t$ balances targeted interventions with general training coverage. Groups without suitable examples remain acquisition targets rather than being assigned unsupported sampling mass. Event-aware temporal sampling retains the relevant interaction and its consequences. Training on $P_t$ with the standard model objective produces $M_{t+1}$.

\textbf{Feedback from model updates.}
We reevaluate $M_{t+1}$ under the same diagnostic protocol and record the observed capability changes,
\begin{equation}
 \Delta_t(g)=s_{t+1}(g)-s_t(g).
 \label{eq:rsi-feedback}
\end{equation}
Each intervention record includes the targeted failure groups, data-selection and annotation decisions, acquisition and training costs, improvements in target capabilities, and regressions elsewhere. For example, a weak improvement in surface-interaction scores after adding water-scene videos may indicate that the selected clips lack visible contact or sufficient post-contact context, rather than simply requiring more samples. Such outcomes provide feedback on the usefulness of the data plan, without assuming that any individual intervention fully explains the observed model change.

\textbf{Recursive agent strategy improvement.}
Beyond updating sampling weights, RSI also improves the policy used to construct the training distribution. Let $E_t$ represent current evaluation evidence, $D_t$ the available data and annotations, $H_t$ accumulated intervention outcomes, and $A_t$ the agent's current decision strategy. The data construction process and its subsequent revision can be summarized as
\begin{equation}
 P_t=A_t(E_t,D_t,H_t),\qquad
 A_{t+1}=\operatorname{Revise}(A_t,H_{t+1}),
 \label{eq:rsi-strategy}
\end{equation}
where $A_t$ denotes the complete data-planning and mixture-construction procedure, including Eq.~\eqref{eq:rsi-mixture}. The agent periodically reflects on repeated successes and failures to propose bounded changes to its persistent diagnosis instructions, retrieval criteria, annotation-repair decisions, temporal sampling rules, or mixture settings. For example, ineffective surface-interaction interventions can lead to a stricter requirement for visible contact and subsequent material response, rather than repeated retrieval by scene category alone. The underlying agent language model remains fixed; the evolving components are its decision rules and configurations, consistent with reflective prompt optimization~\cite{agrawal2026gepa}.

Candidate strategy revisions are assessed by short continuation experiments from a common model checkpoint under matched acquisition and training budgets. A revised strategy is retained only when it improves the predefined aggregate diagnostic validation score without substantial regressions in other monitored capabilities; otherwise, the previous strategy is preserved. This use of downstream model performance to evaluate adaptation decisions is related to self-adapting learning approaches~\cite{zweiger2025selfadapting}. Diagnostic and strategy-validation cases are separated from the final held-out physics benchmark, which is not used to guide data or strategy updates. Through the interaction of these two feedback loops, RSI progressively refines both what data the world model learns from and how future data improvements are selected.

\subsection{Causal Student Training and Progressive Distillation}
\label{sec:distillation}

\begin{figure}[tbp]
  \centering
  \includegraphics[width=\linewidth]{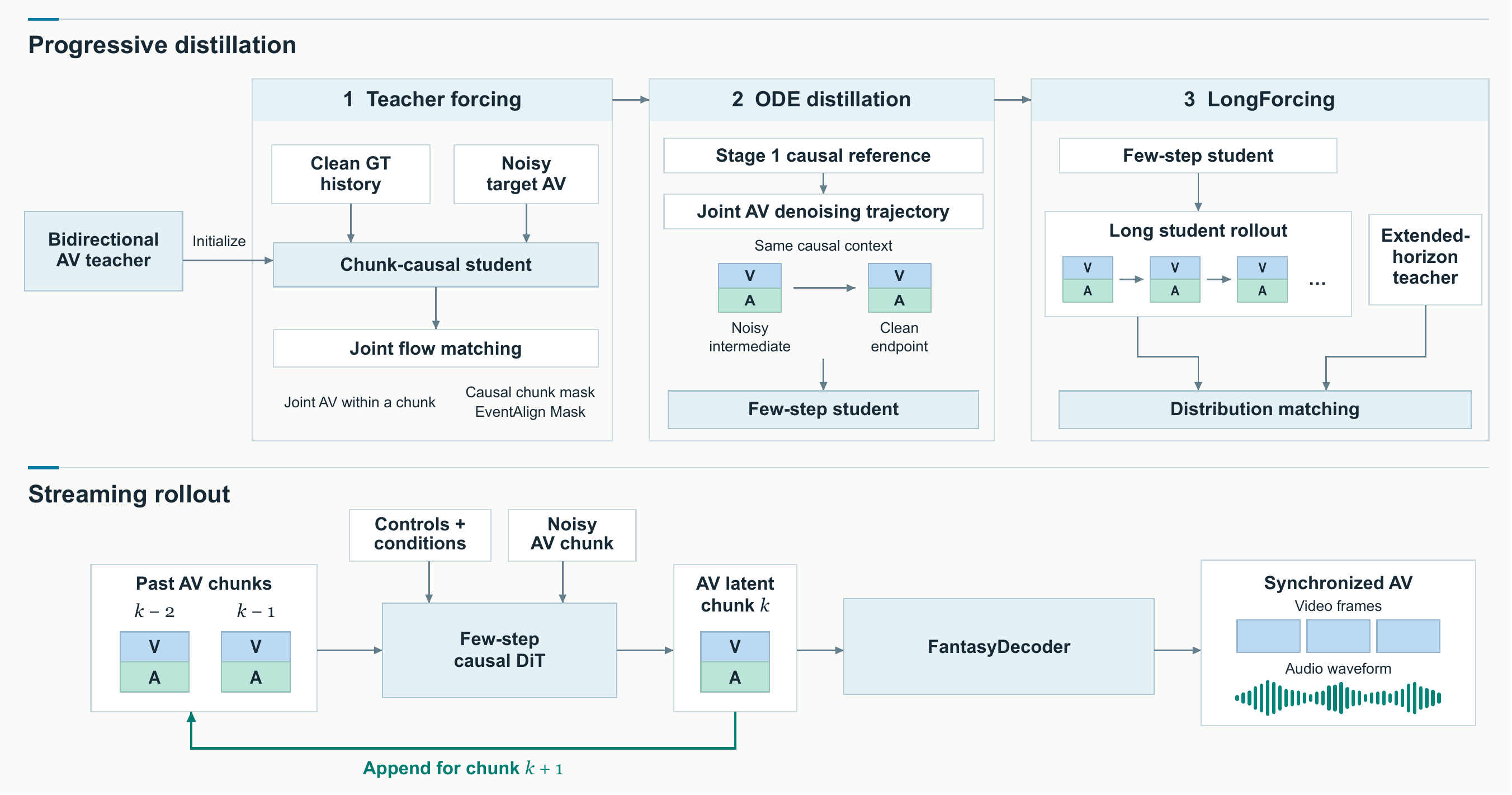}
  \caption{\textbf{Progressive distillation and streaming rollout in Halo.}
  Three training stages adapt the bidirectional teacher into a few-step causal student. During rollout, each generated audiovisual latent chunk is appended to the history and decoded into synchronized video frames and audio by the streaming \textit{FantasyDecoder}.}
  \label{fig:causal-distillation}
\end{figure}

Following ABot-World-0~\cite{abotworld0report}, we distill Halo's bidirectional teacher into a causal student (Figure~\ref{fig:causal-distillation}). Each chunk pairs three video latent frames with the audio latents for the same time interval. The student models the next chunk with the joint distribution
\begin{equation}
  p_\theta\!\left(
    \mathbf{Z}_k^v, \mathbf{Z}_k^a
    \,\middle|\, \mathcal{H}_{<k}, \mathbf{a}_k, \mathbf{c}_k
  \right),
  \label{eq:causal-generation}
\end{equation}
where \(\mathbf{Z}_k^v\) and \(\mathbf{Z}_k^a\) denote the current video and audio chunks, \(\mathcal{H}_{<k}\) contains previously generated audiovisual chunks, \(\mathbf{a}_k\) contains the current control signals, and \(\mathbf{c}_k\) contains the scene description, time-localized event prompts, and reference images. After each generation step, both modalities are appended to the history for subsequent interactions.

\textbf{Stage 1. Teacher forcing.}
We initialize the student from the trained bidirectional teacher and impose causal attention between chunks. During training, we use clean ground-truth latents for the history and add noise separately to the video and audio latents of the target chunk. The student learns under the joint flow-matching objective. Video and audio attend jointly within the target chunk. Across chunks, the causal mask restricts context to preceding chunks. The EventAlign mask separately restricts access to local event prompts. Together the two masks determine the audiovisual context and event conditions available at each generation position.

\textbf{Stage 2. Ordinary differential equation (ODE) distillation.}
The resulting causal model still needs multiple denoising iterations. We use it as the reference model to generate joint denoising trajectories under the same audiovisual history, controls, and text conditions. We pair intermediate noisy states with their clean endpoints and train the student to predict those endpoints in fewer denoising steps. Both targets come from the same conditional rollout, allowing the student to learn how video, sound, and event correspondence evolve together. The reference model and student use the same causal context, matching the information available during online generation.

\textbf{Stage 3. LongForcing.}
During continuous generation, the student repeatedly conditions on its own audiovisual outputs~\cite{zhu2026longforcing}. Accumulating errors can cause drift in scene state, audio content, or the correspondence between sound and visual events. LongForcing extends distribution-matching supervision to longer trajectories generated by the student itself. An extended-horizon teacher supervises those rollouts during distribution-matching distillation, covering history states rarely encountered in short-clip training. The goal is to adapt the student to self-generated histories so that it can sustain action responses, physical interactions, and audiovisual continuity over longer rollouts.

\subsection{Streaming Inference and Deployment}
\label{sec:deployment}

\begin{figure}[!t]
\centering
\includegraphics[width=\linewidth]{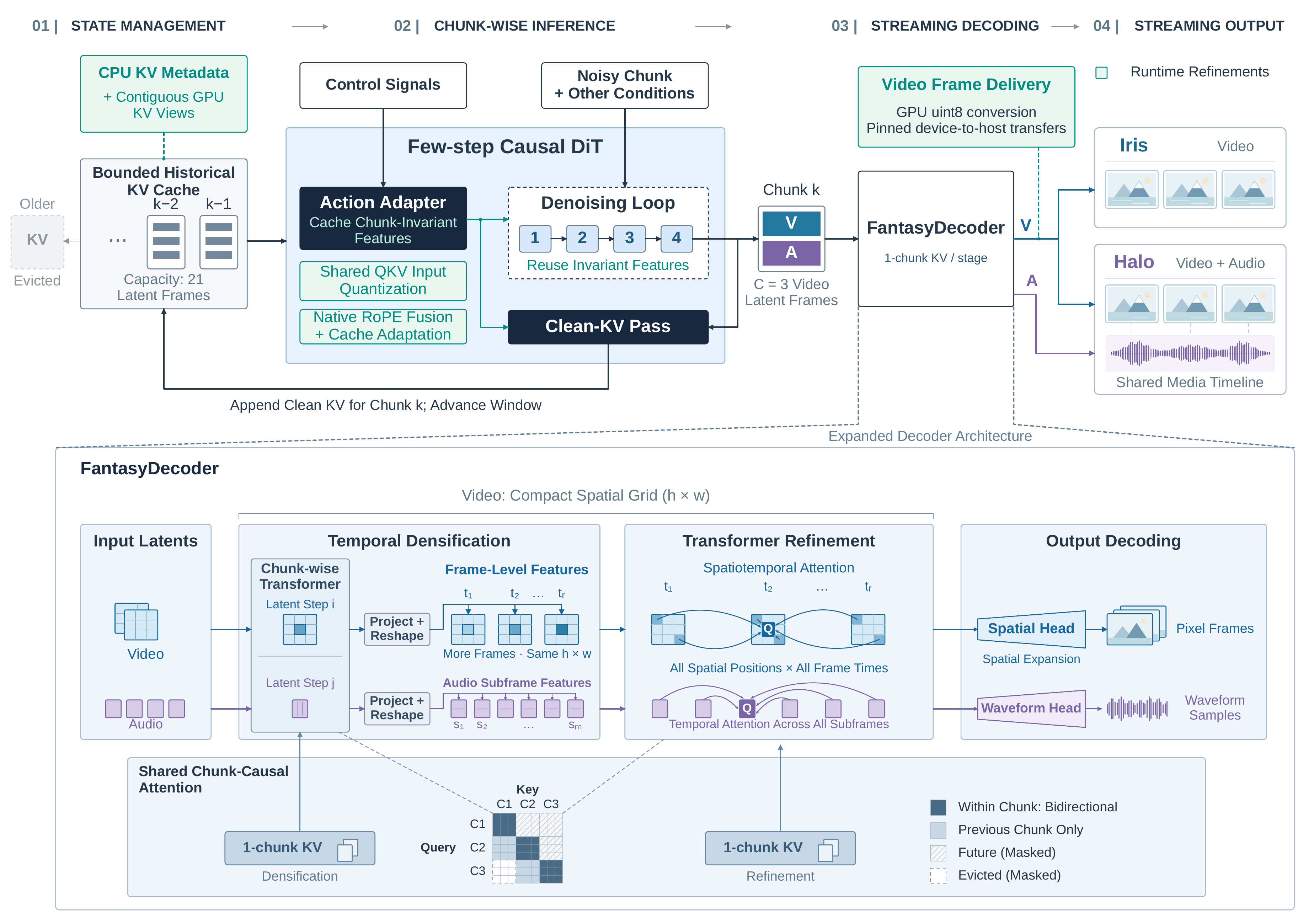}
\caption{\textbf{Streaming inference and \textit{FantasyDecoder}.} The upper tier combines controls with bounded inference history to generate chunks and deliver media streams. Blue and purple denote video and audio; neutral gray-blue identifies operator types used by both decoder paths. A chunk-wise Transformer followed by modality-specific projection and reshape expands latent features in time. Video refinement aggregates spatial and temporal positions, while audio refinement aggregates subframes, subject to the shared chunk-causal rule. The two modalities have no cross-modal feature interaction. Each decoder stage independently retains and replaces one previous chunk's KV states; cache colors match the visible historical blocks. Within-chunk blocks are fully bidirectional. Future and evicted chunks are both masked, with distinct visual patterns. Here, $C=3$ counts video latent frames per generated chunk, while $C_1$--$C_3$ index chunks and $i,j$ denote modality-specific latent times. Feature counts, temporal shades, and mask subcells are schematic and do not specify latent-frame counts or upsampling ratios.}
\label{fig:streaming_runtime}
\end{figure}

Moving from offline clip synthesis to closed-loop simulation makes each generated observation part of the control loop. The system must deliver observations promptly, sustain output throughput, and keep historical state bounded as the rollout grows. \textit{ABot-World-0.5} designs its decoder and runtime around a shared unit of execution: the autoregressive latent chunk (Figure~\ref{fig:streaming_runtime}). At each iteration, the model combines incoming controls with a sliding-window history to generate the next chunk. The chunk updates the inference state for subsequent generation and provides the latents for the next segment of the media stream. To make this second path efficient, \textit{FantasyDecoder}, an asymmetric, temporal-first streaming audiovisual decoder, reconstructs each chunk using bounded temporal context and refines video on a compact spatial grid before spatial upsampling. The runtime reduces recurring computation and data movement across generation and delivery. Under the evaluated configurations, this design supports high-resolution interactive video on a single GPU in Iris and real-time synchronized audiovisual streaming in Halo.

\textbf{\textit{FantasyDecoder} for streaming audiovisual decoding.} To reduce decoding latency, we introduce \textit{FantasyDecoder}, a Transformer-based streaming decoder that reconstructs synchronized video frames and waveform samples from jointly generated video and audio latent chunks. Decoding uses bidirectional attention within each chunk and causal attention across chunks, retaining a bounded historical KV cache to support low-latency audiovisual streaming.

Our decoder prioritizes temporal densification, enabling frame-level interactions on a compact grid before expanding spatial detail. It first upsamples features in time to form frame-level representations, refines them through spatiotemporal attention on the compact latent spatial grid, and finally decodes them
into full-resolution pixels. This enables finer temporal interactions
than tubelet-level decoding while avoiding the costly refinement on
increasingly dense spatial grids used by progressive decoders. Relative
to a spatial-first baseline that expands each spatial axis by $8\times$
before refinement, our design uses $64\times$ fewer refinement tokens
and reduces the quadratic attention cost by $4{,}096\times$.

By modeling frame-level dynamics on a compact spatial grid, our
asymmetric \textit{FantasyDecoder} combines fine-grained temporal interactions with
efficient high-resolution decoding. It achieves the best PSNR, LPIPS, and temporal flicker scores among the evaluated methods (Table~\ref{tab:decoder_comparison}).
Compared with the native causal decoder, it improves PSNR by 0.79\,dB
and reduces LPIPS and temporal flicker by 11.3\% and 13.9\%,
respectively, while delivering $8.26\times$ higher throughput at
68.63 FPS on an RTX A6000 and using 80.2\% less peak GPU memory.
Compared with LightVAE~\cite{abotworld0report}, our decoder improves PSNR by 4.71\,dB and reduces
LPIPS by 58.5\% and temporal flicker by 42.7\%, demonstrating
high-fidelity decoding at interactive rates.

\begin{table}[t]
\centering
\small
\setlength{\tabcolsep}{8pt}
\begin{tabular}{lrrrrr}
\toprule
\textbf{Decoder}
& \textbf{PSNR}$\uparrow$
& \textbf{LPIPS}$\downarrow$
& \textbf{Flicker}$\downarrow$
& \textbf{Throughput (FPS)}$\uparrow$
& \textbf{Memory (GiB)}$\downarrow$ \\
\midrule
Wan2.2 causal decoder
& 32.68 & 0.0582 & 0.02252
& 8.31 & 8.46 \\
LightVAE & 28.76 & 0.1243 & 0.03384
& \textbf{448.29} & \textbf{0.255} \\
\textit{FantasyDecoder}
& \textbf{33.47} & \textbf{0.0516} & \textbf{0.01939}
& 68.63 & 1.673 \\

\bottomrule
\end{tabular}
\caption{
Video reconstruction quality and decoder performance. Bold indicates the best result for each metric. All evaluations are performed on 480p videos with 22 frames.
}
\label{tab:decoder_comparison}
\end{table}

\textbf{Streaming runtime and end-to-end performance.}
Autoregressive chunk-wise rollout repeatedly accesses historical KV states and evaluates action conditioning across denoising steps, making end-to-end throughput sensitive to runtime scheduling and data-movement overhead. Building on the ABot-World-0 runtime~\cite{abotworld0report}, Iris reduces redundant computation and memory movement through CPU-side KV metadata management with contiguous cache views, shared QKV input quantization, reuse of chunk-invariant action-adapter intermediates, and native RoPE fusion with cache adaptation. GPU \texttt{uint8} conversion paired with pinned device-to-host transfers further reduces frame-preparation and transfer overhead. These runtime refinements introduce no additional model approximation to the selected low-bit configuration.

On a single NVIDIA RTX 5090 GPU at $1280\times704$, the optimized Iris configuration with LightVAE reaches \textbf{21.05 FPS}, compared with \textbf{15.60 FPS} for the native ABot-World-0 configuration under the same measurement protocol, representing a \textbf{34.9\%} throughput improvement (Table~\ref{tab:system_boundary}). With \textit{FantasyDecoder}, the complete runtime reaches \textbf{16.97 FPS} using SageAttention2~\cite{zhang2024sageattention2}, FP8 linear layers, and shared input quantization in the decoder; these low-precision decoder kernels introduce additional numerical approximation.

\begin{table}[t]
\centering
\footnotesize
\setlength{\tabcolsep}{5pt}
\begin{tabularx}{\linewidth}{@{}llXr@{}}
\toprule
\textbf{Ver.} & \textbf{Decoder} & \textbf{Runtime configuration} & \textbf{FPS} \\
\midrule
0 & LightVAE & Native runtime, best measured run & 15.60 \\
0.5 & LightVAE & Complete runtime & \textbf{21.05} \\
0.5 & \textit{FantasyDecoder} & Complete runtime; SageAttention2, FP8 linear layers, shared input quantization & 16.97 \\
\bottomrule
\end{tabularx}
\caption{End-to-end streaming performance of Iris on one RTX 5090 GPU at $1280\times704$, with batch size one, three latent frames per chunk, and four denoising steps plus a clean-KV pass. The 0.5 configurations use MXFP4 and SageAttention2 for DiT execution. Steady-state throughput includes DiT inference, decoding, and frame output; video encoding, network transport, and display are excluded.}
\label{tab:system_boundary}
\end{table}

Beyond visual-only rollout, Halo supports joint audio-video streaming on a shared media timeline with a target playback rate of 24 FPS. 
Paired with \textit{FantasyDecoder} for streaming audiovisual decoding, it achieves \textbf{24 FPS} at \textbf{480p} on a single NVIDIA B200 GPU and \textbf{24 FPS} at \textbf{720p} across four B200 GPUs.

\subsection{Self-Evolving Prompt Harnesses for Live Interaction}
\label{sec:promptharness}
\begin{figure}[!t]
  \centering
  \includegraphics[width=\linewidth]{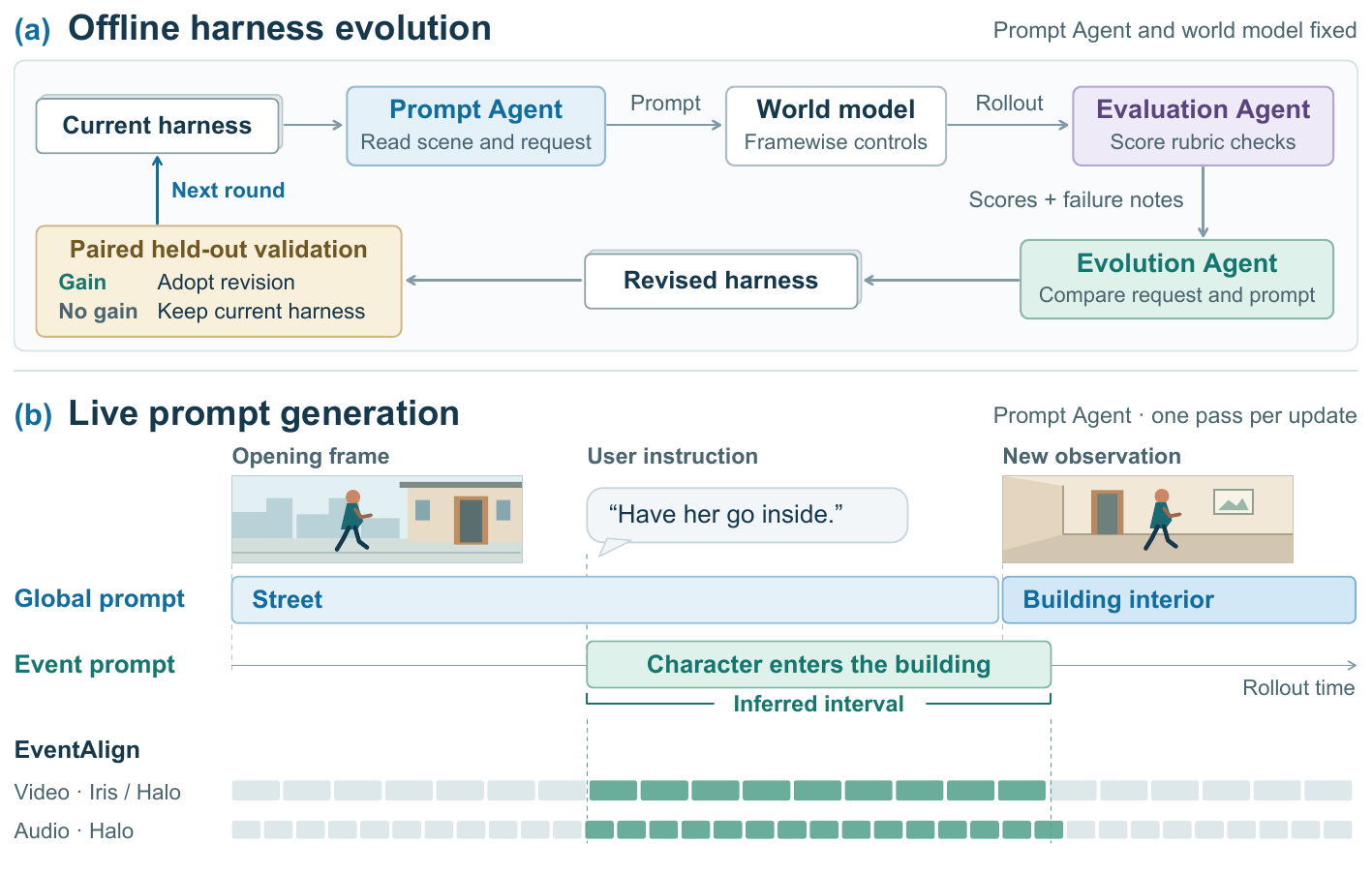}
  \caption{\textbf{Self-evolving prompt harnesses.} (a) In each round, the Prompt Agent writes prompts for development cases, the Evaluation Agent scores the world model's rollouts, and the Evolution Agent compares the feedback with the requests and prompts to revise the harness. The revision replaces the current harness only if it improves held-out scores under matched initial frames, controls, and seeds. (b) During live interaction, the Prompt Agent uses the frozen harness to initialize the scene, infer the event interval, and update the global prompt when it observes the character indoors. Colored latent blocks mark the active interval.}
  \label{fig:prompt-harness}
\end{figure}

In our training corpus, annotators observe a complete clip before describing its events and their visible consequences (Section~\ref{sec:temporal-annotation}). During live interaction, users issue brief instructions before those consequences unfold and often leave details implicit in the scene. For example, a user looking at a character beside a shallow pool might say \emph{have her walk through it slowly}. Even when a multimodal prompt-writing agent resolves these references and infers the expected physical outcome, stating the right event does not guarantee that the world model renders it: which details appear in the rollout depends on how the prompt is structured and phrased, and this sensitivity differs between Iris's video-only backbone and Halo's joint audiovisual backbone. We adopt our \textit{FantasyEvo} framework~\cite{fantasyevo2026} after model training is complete to learn a separate \emph{prompt harness} offline for Iris and Halo from each model's rollout feedback, keeping both the prompt-writing agent and the trained world model fixed (Figure~\ref{fig:prompt-harness}). Extending \textit{FantasyEvo} from single-clip generation to continuous interaction, each harness provides a reusable set of rules that guides the agent in writing the initial global scene prompt, generating local event prompts with their active intervals, and deciding when to revise the global prompt as the scene evolves.

\textbf{Initializing the harness from annotation conventions.}
Both harnesses start from the same baseline rule set, combining our global-scene and local-event annotation conventions (Section~\ref{sec:temporal-annotation}) with default rules for estimating event intervals and updating the global prompt across scene transitions. Under this initial harness, the global prompt establishes the visual style, setting, principal subjects, and spatial relationships that provide shared context across events. Each local prompt identifies the actor, action, and target, preserves requested constraints such as pace or duration, and states the expected physical response when specified by the user or clearly implied by the scene. In the pool example, the global prompt places the character beside the shallow water, and the local prompt expresses both the requested motion and its expected effect, such as \emph{The character walks slowly through the shallow pool, disturbing the water and creating ripples.}

\textbf{Refining the harness from rollout feedback.}
For each model, we refine its harness on a fixed suite of interaction scenarios disjoint from all evaluation benchmarks. Each scenario pairs an initial frame, framewise controls, and one or more user instructions with observable checks covering four aspects of the rollout. \emph{Action execution} checks whether the requested motion occurs under the stated constraints, and \emph{physical outcome} assesses whether the expected material or object response follows. \emph{Scene integrity} tracks the consistency of unaffected subjects and background geometry, while \emph{visual fidelity} evaluates appearance and temporal stability. We split the suite into development scenarios whose failures guide rule revisions and held-out validation scenarios that solely determine whether a revision is kept.

Following \textit{FantasyEvo}'s self-evolving loop (Figure~\ref{fig:prompt-harness}(a)), the prompt-writing agent applies the current harness to the development scenarios in each round, and the trained world model generates action-conditioned rollouts. An evaluation agent scores sampled frames against the scenario checks and records concise failure notes. Before proposing a general, task-agnostic edit, an evolution agent compares these notes with the original instructions and generated prompts to diagnose where information was lost. When a prompt omits a constraint such as pace, leaves a target ambiguous, misjudges an active interval, or retains a global description that has grown outdated after a scene change, the revision tightens the rules for content selection, timing, or scene updates. When a prompt already states the intended interaction and outcome yet the rollout repeatedly misses it, the revision adjusts how that information is organized or phrased for the target model. In the pool scenario, for instance, if the character wades across still water despite the initial prompt mentioning ripples, a revised rule can require anchoring surface responses to the moment and point of contact, such as \emph{as each foot enters the water, ripples spread outward from the point of contact}. Failures that persist regardless of phrasing reflect capability limits of the trained model rather than prompt-level loss, and are set aside so they do not distort the harness. Each candidate harness is then compared with the current version on the validation scenarios under matched initial frames, controls, and random seeds so that scenario difficulty and sampling variance cancel. Only revisions that improve validation performance are retained, while rejected edits stay in the evolution history to avoid repetition; once offline refinement finishes, the final accepted harness is frozen for inference.

\textbf{Applying the frozen harness during live interaction.}
Guided by the frozen harness, live prompt generation uses a single agent pass per update without test-time rollout-and-revision loops (Figure~\ref{fig:prompt-harness}(b)). At the start of a rollout, the prompt-writing agent produces the initial global prompt from the opening frame and any user-provided scene description. When the user introduces or updates an event, the agent interprets the instruction using the active global prompt, current frame, and interaction history, writing a local event prompt and inferring its active interval from the requested action, scene context, and any user-specified timing. EventAlign (Section~\ref{sec:taec}) maps this interval onto the rollout timeline to associate the prompt with the corresponding video latents in Iris and Halo and with the synchronized audio latents in Halo.

As the rollout progresses, the agent also checks new observations against the harness rules to decide whether a scene transition calls for revising the global prompt. When a character moves from a street into a building, for example, the agent updates the global setting to the observed interior so that subsequent interactions remain grounded in the new environment (Figure~\ref{fig:prompt-harness}(b)). Each newly generated chunk conditions on the current global prompt and any local event prompt active during that chunk's interval, while the action encoder processes incoming framewise controls in parallel.

%% file: sections/evaluation.tex
\section{Evaluation}
\label{sec:evaluation}

\subsection{Physics Benchmark and Scoring}
\label{sec:physics-benchmark}
We evaluate \textit{ABot-World-0.5} through a dedicated physics benchmark and comparisons on WBench Navigation. Our physics benchmark examines physical behavior and interaction, with each case specifying an initial frame, control and event conditions, and the physical phenomena to inspect. WBench Navigation compares Halo with other world models across video quality, setting adherence, interaction adherence, consistency, and physical plausibility.

\begin{figure}[hb]
    \centering
    \includegraphics[width=1.0\linewidth]{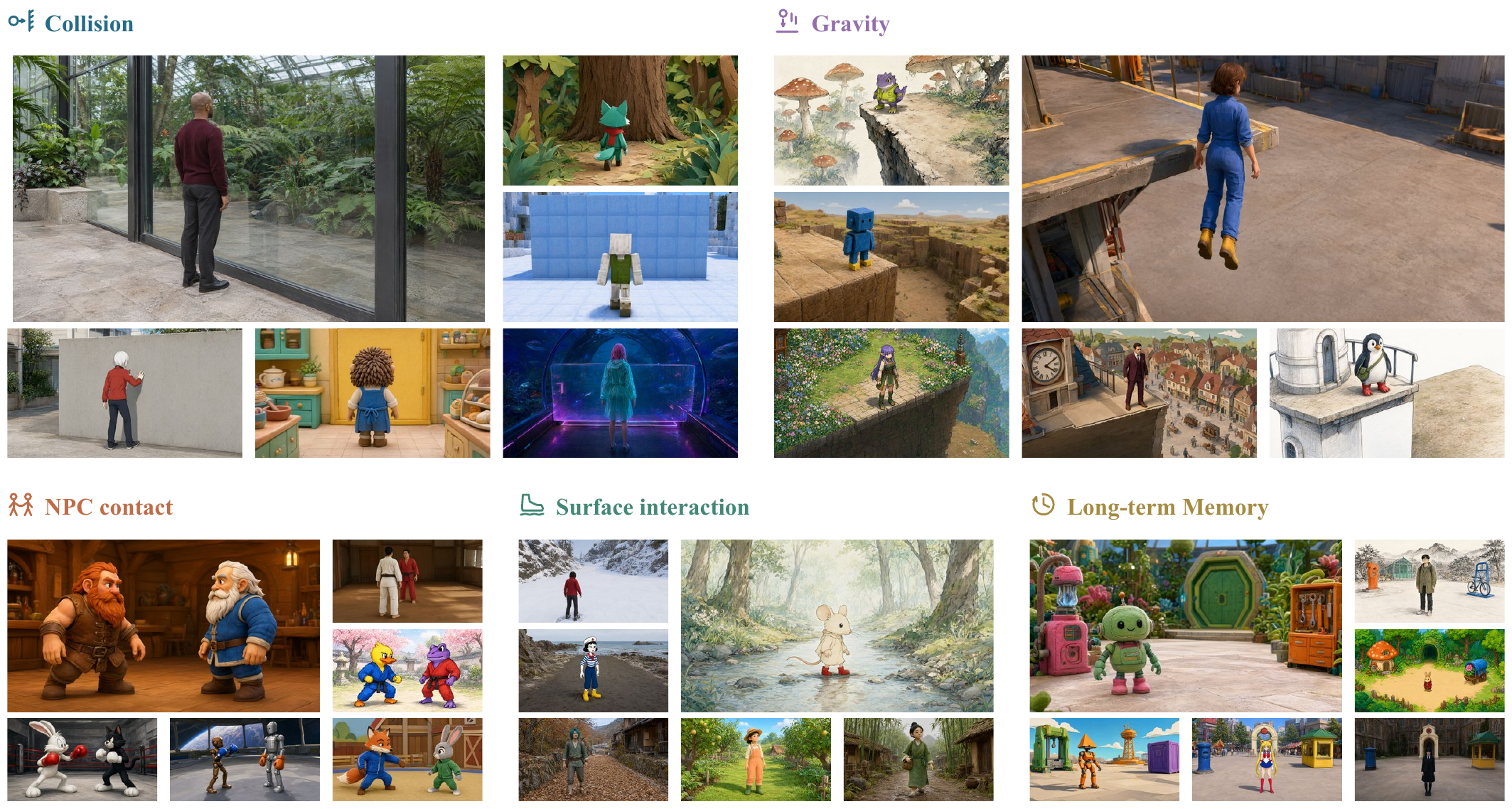}
    \caption{\textbf{Diversity of evaluation scenarios.} Examples are organized into five dimensions: collision, gravity, NPC contact, surface interaction, and long-term memory. Each dimension spans varied environments, characters, and visual styles, from photorealistic scenes to illustrated and stylized 3D worlds. }
    \label{fig:physics_gallery}
\end{figure}
\textbf{Physics evaluation.}
\begin{figure}
    \centering
    \includegraphics[width=1.0\linewidth]{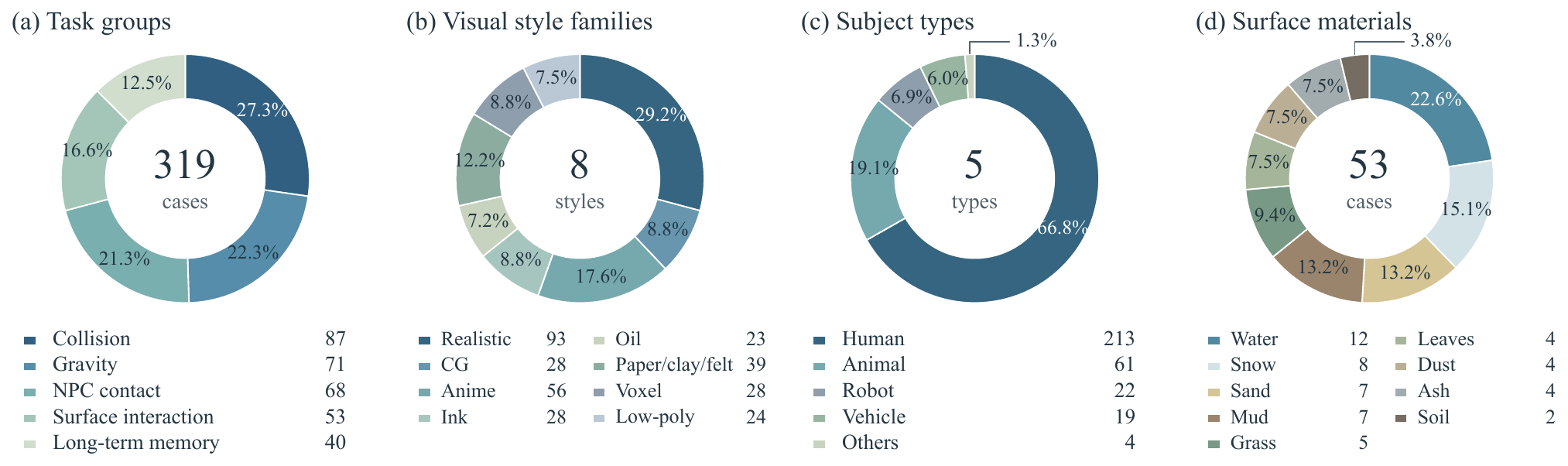}
    \caption{Composition of the physics benchmark across (a) physical task groups, (b) visual style families, (c) subject types, and (d) surface materials. Panels (a)--(c) summarize all 319 cases, while (d) covers the 53 surface-interaction cases. Percentages indicate the proportion of cases within each panel, and legends report case counts. }
    \label{fig:physics-coverage-statistics}
\end{figure}
We sample the full clip at 3 FPS and provide the judge with the scene description, action conditions, and applicable evaluation criteria. The 319 benchmark cases are partitioned into five mutually exclusive physical dimensions (shown as task groups in Figure~\ref{fig:physics-coverage-statistics}(a)). \textbf{Collision} assesses whether contact respects object boundaries and produces plausible blocking, deflection, or displacement without interpenetration. \textbf{Gravity} assesses whether unsupported characters and objects fall naturally, follow plausible trajectories, and land consistently with the supporting surface. \textbf{NPC contact} assesses whether player--NPC interactions produce coherent contact, motion, and reactions consistent with the action performed. \textbf{Surface interaction} assesses material-dependent responses, such as footprints in snow, tracks in sand, and splashes or ripples in water. \textbf{Long-term memory} assesses whether object locations, surface traces, and other physical scene states remain consistent after occlusion or after the camera leaves and revisits a region.
Figure~\ref{fig:physics_gallery} presents representative scenarios for these five dimensions, while Figure~\ref{fig:physics-coverage-statistics} summarizes the case distribution across physical dimensions (task groups), visual style families, subject types, and surface materials.

Following the Causal Fidelity rubric in WBench~\cite{ying2026wbench}, we use Qwen3.8-27B~\cite{qwen2026qwen38} as the judge throughout this benchmark. For each case, the judge assigns an overall score (T1) for general physical and causal consistency and a target-dimension score (T2) for the primary phenomenon under test. Both use a 0--3 scale: 3 indicates natural and consistent behavior; 2 indicates one or two noticeable issues; 1 indicates several violations or one severe failure; and 0 indicates that the behavior largely fails. We compute each case score as $\frac{\mathrm{T1}+\mathrm{T2}}{2}\times\frac{100}{3}\in[0,100]$, average these case scores within each of the five benchmark dimensions, and define the overall physics score as the unweighted mean of the five dimension scores.

% The CF score weights the overall score and the mean of the applicable dimension-specific scores equally and normalizes the result to $[0,1]$:
% \begin{equation}
%   \mathrm{CF}_i =
%   \frac{\mathrm{T1}_i + \frac{1}{|D_i|}\sum_{d\in D_i}\mathrm{T2}_{i,d}}{6},
%   \label{eq:causal-fidelity}
% \end{equation}
% where $D_i$ is the set of dimensions annotated for case $i$.

\begin{table}[!htbp]
  \centering
  \small
  \begin{tabularx}{\linewidth}{@{}X*{6}{c}@{}}
    \toprule
    \textbf{Model} & \textbf{Average} \(\uparrow\) & \textbf{Quality} \(\uparrow\) & \textbf{Setting} \(\uparrow\) &
    \textbf{Interaction} \(\uparrow\) & \textbf{Consistency} \(\uparrow\) & \textbf{Physical} \(\uparrow\) \\
    \midrule
    \textbf{\textit{ABot-World-0.5} Halo} & \textbf{84.8} & 81.1 & 88.8 & 88.6 & 91.4 & \textbf{74.2} \\
    Jelly-World & 82.7 & 81.2 & 79.2 & \textbf{89.8} & \textbf{91.8} & 71.3 \\
    VWA-World & 82.4 & 82.1 & 86.6 & 82.5 & 89.2 & 71.6 \\
    CausalPDD & 81.8 & 81.2 & 76.0 & 89.2 & 88.9 & 73.5 \\
    XGEN-Jing (bidirectional) & 81.7 & \textbf{82.4} & \textbf{91.0} & 75.6 & 88.1 & 71.5 \\
    Alaya-EVOKE-Turbo & 80.9 & 81.9 & 82.1 & 83.9 & 88.1 & 68.7 \\
    XGEN-Jing (4-step AR) & 79.7 & 81.3 & 90.2 & 78.7 & 83.7 & 64.6 \\
    \bottomrule
  \end{tabularx}
    \caption{WBench Navigation results under the Qwen3.8-27B judge (as of December 1, 2026). Bold indicates the best result for each metric.}
    \label{tab:wbench}
\end{table}
\textbf{Comparative evaluation.}
To complement our evaluation of specific physical phenomena, we use
the 158-case Navigation split of WBench~\cite{ying2026wbench} to
compare Halo with other world models across video quality, setting
adherence, interaction adherence, consistency, and physical plausibility.
As of December 1, 2026, \textit{ABot-World-0.5} Halo ranks first
in both Average (84.8) and Physical (74.2) among the 15 public
entries evaluated with Qwen3.8-27B~\cite{wbench2026leaderboard}.
Table~\ref{tab:wbench} presents these results alongside selected
baselines evaluated with the same judge.
Alaya-EVOKE-Turbo~\cite{alayalab2026evoketurbo} provides a common reference across judge versions,
scoring 82.0/74.0 in Average/Physical under Doubao-Seed-2.0-lite
and 80.9/68.7 under Qwen3.8-27B. Under Qwen3.8-27B,
Halo exceeds this shared baseline by 3.9 points in Average
and 5.5 points in Physical. The held-out physics benchmark measures specific phenomena, while WBench Navigation measures how physical plausibility relates to broader interaction performance.

\subsection{Scaling Data and Comparing Model Configurations}
\label{sec:scaling-evaluation}

\begin{figure}[htbp]
    \vspace{-0.4em}
    \centering
    \includegraphics[width=1.0\linewidth]{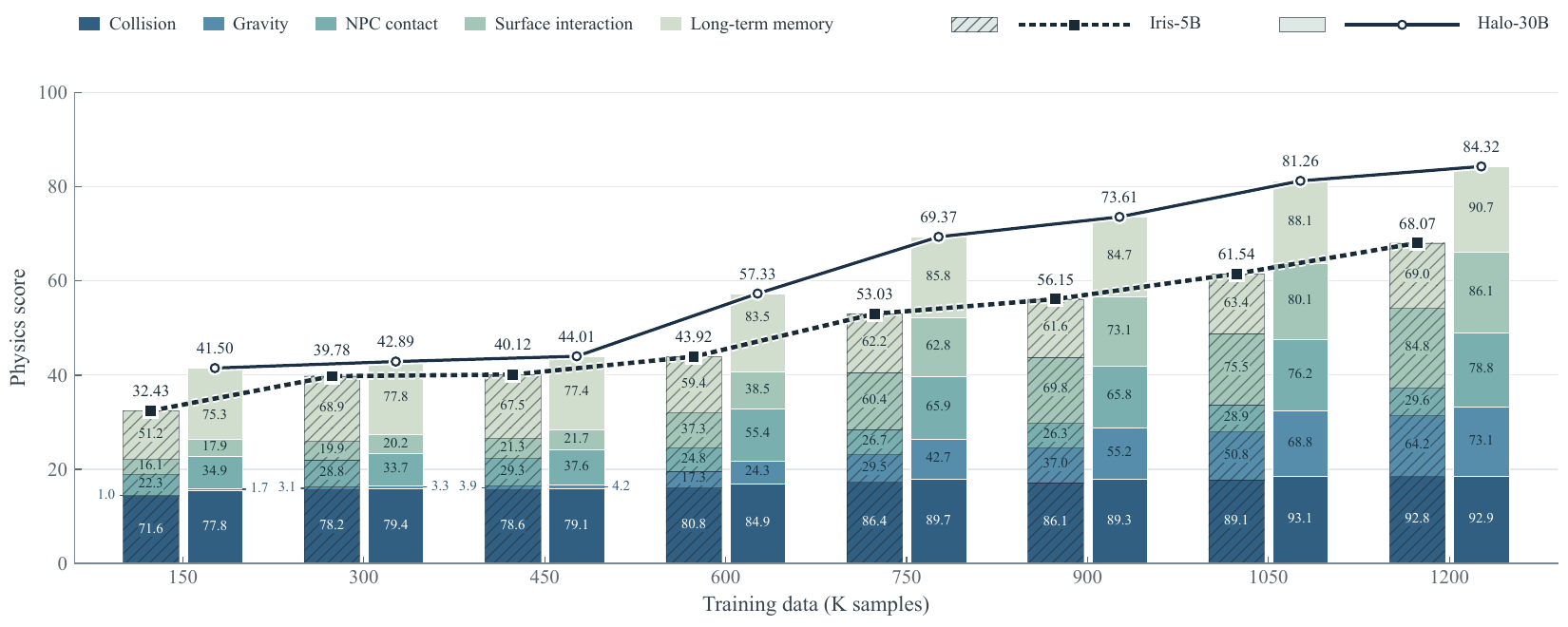}
    % \caption{Overall and dimension-specific physics scores across training-set sizes. Dimension-specific means are rescaled to 0--100.}
    \caption{\textbf{Overall and per-dimension physics scores across training-set sizes.} All scores are on a 0--100 scale. Line markers indicate the overall score (the unweighted mean of the five dimensions); stacked segments are plotted at one-fifth height so that the total bar height matches the overall score, while in-bar labels report each dimension's 0--100 score.}
    \label{fig:physcis-scaling-curve}
    \vspace{-0.4em}
\end{figure}

We compare physical behavior across training data and model scales using the same evaluation cases, controls, and scoring protocol. Figure~\ref{fig:physcis-scaling-curve} shows that expanding the training corpus from 150K to 1.2M samples more than doubles overall physical reliability for both Iris-5B (32.43 to 68.07, $2.1\times$) and Halo-30B (41.50 to 84.32, $2.0\times$), with Halo-30B consistently outperforming Iris-5B across all evaluated data scales.

Halo-30B also achieves higher sample efficiency. With 750K training samples, it reaches 69.37, exceeding the 68.07 achieved by Iris-5B at 1.2M samples and matching its overall performance with 37.5\% fewer samples. The dimension-specific scores nevertheless reveal distinct capability profiles at comparable aggregate levels.

Scaling benefits further diverge across physical phenomena. Expanding the corpus to 1.2M samples elevates previously near-failing dynamics into consistent behavior---lifting gravity from 1.0 to 64.2 for Iris-5B and from 1.7 to 73.1 for Halo-30B, while raising surface interaction roughly fivefold (16.1 to 84.8 and 17.9 to 86.1)---and brings both models close on local physical contact (collision: 92.8 vs.\ 92.9; surface interaction: 84.8 vs.\ 86.1). In contrast, Iris-5B largely plateaus beyond 300K samples on NPC contact (28.8 at 300K to 29.6 at 1.2M) and long-term memory (68.9 to 69.0), whereas Halo-30B continues scaling to 78.8 ($2.7\times$ Iris-5B) and 90.7. Data scaling can therefore close gaps in local contact, while multi-agent dynamics and long-horizon state persistence depend on the model's ability to exploit it. Since Iris and Halo also differ in architecture and adaptation, these differences reflect their combined effects alongside model capacity.

\subsection{Qualitative Results}
\label{sec:qualitative}

We present keyframes from selected \textit{ABot-World-0.5} rollouts in temporal order to examine how control inputs and event prompts affect character actions, robot manipulation, and scene state. The examples also show how these interactions continue across the stages of a single audiovisual rollout.

\begin{figure}[htbp]
\centering
\includegraphics[width=\linewidth]{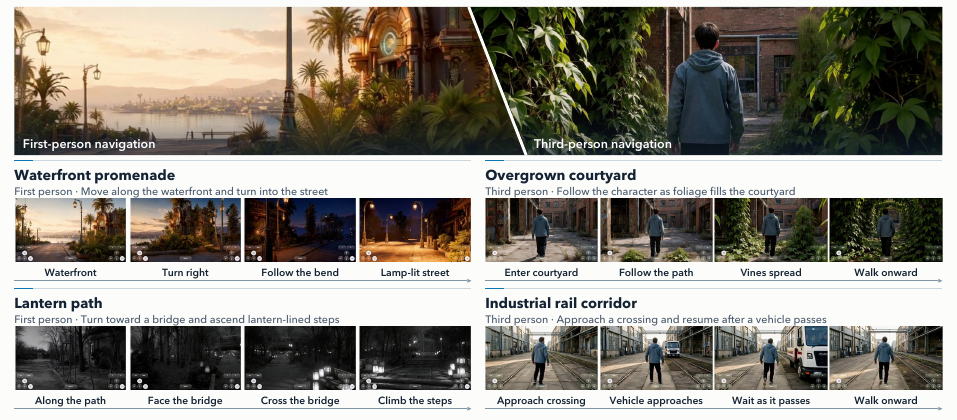}
\caption{\textbf{First- and third-person navigation.} Each viewpoint is illustrated by two keyframe sequences with the original WASD overlays.}
\label{fig:qualitative-navigation}
\end{figure}

\noindent\textbf{Navigation.}
Figure~\ref{fig:qualitative-navigation} shows two examples per viewpoint. In first person, the camera turns from a waterfront promenade into a lamp-lit street and, in a separate scene, turns toward a bridge, crosses it, and ascends lantern-lined steps. In third person, the camera follows a visible character through a courtyard as foliage spreads. In the rail corridor, the character pauses for a passing vehicle and resumes walking. The native WASD overlays show the movement inputs alongside the generated frames.

\noindent\begin{minipage}{\linewidth}
\textbf{Third-person interaction.}
The vehicle examples in Figure~\ref{fig:qualitative-interaction} show the actions needed to switch from walking to driving or riding. The character opens the car door, gets in, and drives away. The motorcycle and horse examples both show mounting, riding, and returning to the ground. Separate sequences show a crouch followed by a return to standing, acceleration from a walk to a sprint, and an airborne phase between takeoff and landing. In the aiming example, the camera shifts over the character's shoulder before the shot, after which the smoke disperses. The melee sequence shows the characters close the distance and an opponent recoil after a strike.
\par\smallskip
\captionsetup{type=figure}
\centering
\includegraphics[width=\linewidth]{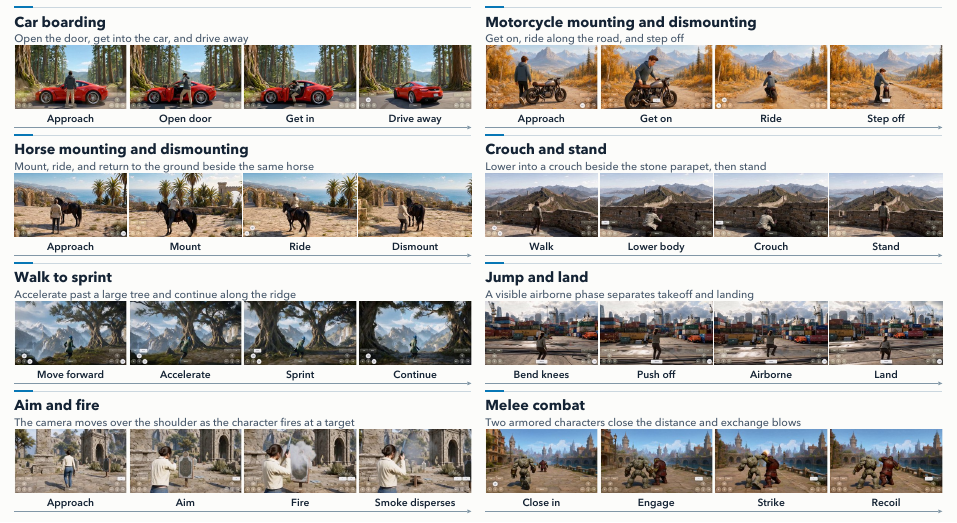}
\caption{\textbf{Third-person interactions.} Eight sequences illustrate vehicle and horse transitions, locomotion, aiming and firing, and melee combat. Read each sequence from left to right.}
\label{fig:qualitative-interaction}
\end{minipage}\par

\noindent\begin{minipage}{\linewidth}
\textbf{Prompt-driven event direction.}
Figure~\ref{fig:qualitative-prompt} pairs a summary of each prompt with the generated frames. The musician prompt yields an accordionist who enters and joins the two performers. The spacecraft descends toward the landing area as its exhaust spreads near the ground. In the harbor, a light in the mist resolves into a hull and visible sails. In the castle scene, the gate opens before the dragon approaches the returning trainer. These examples show how local prompts direct changes that can unfold over several frames.
\par\smallskip
\captionsetup{type=figure}
\centering
\includegraphics[width=\linewidth]{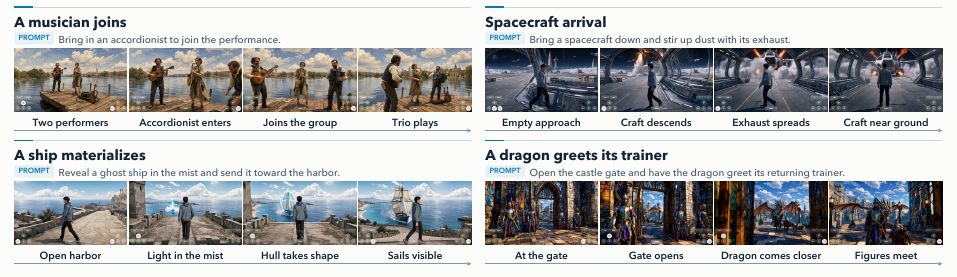}
\caption{\textbf{Prompt-driven event direction.} The local prompt is scheduled at 5~s in each rollout. Its summary appears above the corresponding generated keyframes.}
\label{fig:qualitative-prompt}
\end{minipage}\par

\noindent\begin{minipage}{\linewidth}
\textbf{Continuous audiovisual rollout.}
Figure~\ref{fig:qualitative-long-rollout} follows a single long sequence on a forest road. The character travels on foot, clears a wooden barrier, and moves on after an encounter. A prompt brings a red car onto the road. The character enters it and continues driving as the surface becomes wet in rain and then covered in snow. The same road and red car remain visible through the weather transition. The audio waveform spans the entire sequence and shares its time axis.
\par\smallskip
\captionsetup{type=figure}
\centering
\includegraphics[width=\linewidth]{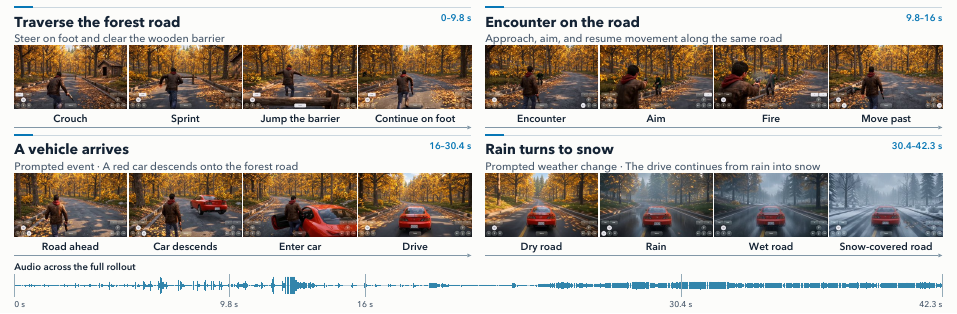}
\caption{\textbf{A long forest-road rollout.} Keyframes depict traversal and obstacle clearance (0--9.8~s), a roadside encounter (9.8--16~s), the transition to driving (16--30.4~s), and the change from rain to snow (30.4--42.3~s). The waveform covers the full rollout.}
\label{fig:qualitative-long-rollout}
\end{minipage}\par

\begin{figure}[htbp]
\centering
\includegraphics[width=\linewidth]{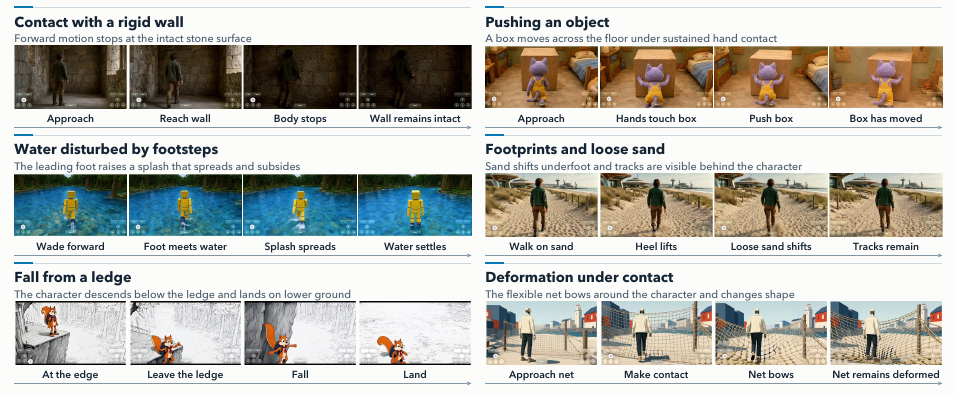}
\caption{\textbf{Physical responses to interaction.} The examples cover a rigid wall, object displacement, water disturbance, footprints, a fall, and flexible-net deformation.}
\label{fig:qualitative-physics}
\end{figure}

\noindent\textbf{Physical reasoning.}
Figure~\ref{fig:qualitative-physics} shows six observable responses to contact and motion. The stone wall stops the character's forward movement and remains intact. The box moves after the character makes hand contact. Footsteps disturb the water and the splash then subsides, while tracks in loose sand remain visible after the character has moved on. The falling character descends after leaving the ledge and lands on lower ground. Contact with the flexible net causes it to bow around the character, with the deformation still visible in the final frame.

\noindent\begin{minipage}{\linewidth}
\textbf{Robot manipulation.}
Figure~\ref{fig:qualitative-robot} shows generated rollouts for three robot embodiments. The Franka arm places an apple in a bowl and pulls open a drawer. The G1 places a book on a shelf and transfers a box from a table to a cart. From the GR-1's viewpoint, the sequence shows a stream of water entering a bowl in one example and two hands folding a towel in another.
\par\smallskip
\captionsetup{type=figure}
\centering
\includegraphics[width=\linewidth]{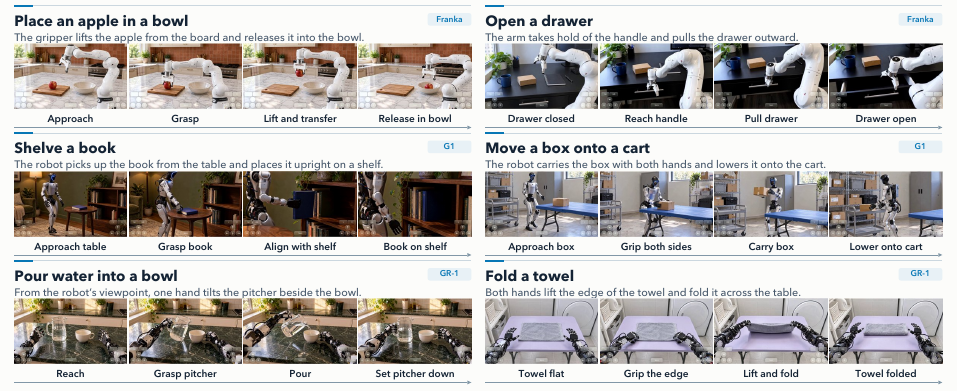}
\caption{\textbf{Generated robot manipulation.} Each row shows two tasks for one robot embodiment.}
\label{fig:qualitative-robot}
\end{minipage}\par

\begin{figure}[htbp]
\centering
\includegraphics[width=\linewidth]{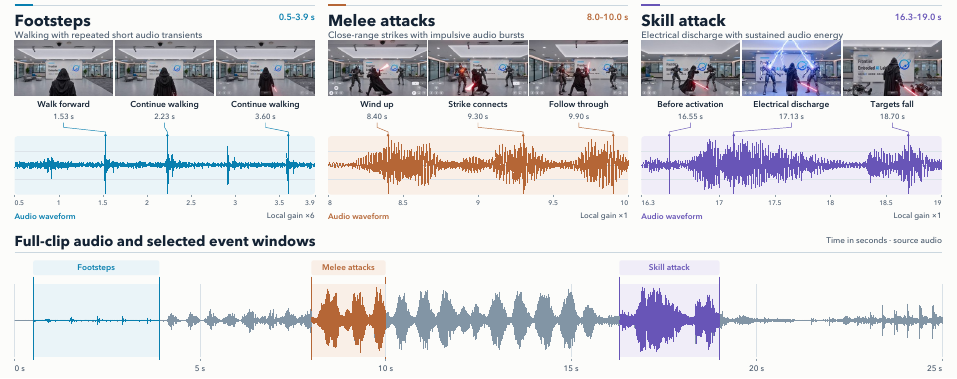}
\caption{\textbf{Audio--visual event alignment in a combat rollout.} Keyframes and waveform excerpts show footsteps, melee attacks, and an electrical skill effect on the source timeline. The lower waveform covers the full 25-second clip. The footstep detail uses a $6\times$ amplitude gain; all other waveforms share one amplitude scale.}
\label{fig:qualitative-audio-alignment}
\end{figure}

\noindent\textbf{Audio--visual event alignment.}
Figure~\ref{fig:qualitative-audio-alignment} examines how the audio changes as a single 25-second rollout progresses from walking to close-range combat and a skill attack. The walking window (0.5--3.9~s) contains repeated, low-amplitude transients associated with footsteps. During melee attacks (8.0--10.0~s), the waveform contains larger, short bursts around the visible strikes, including the contact shown at 9.30~s. In the skill window (16.3--19.0~s), a sustained burst accompanies the electrical discharge, with further transients as the targets fall. Each selected frame is linked to its timestamp on the corresponding local waveform, and the full-clip waveform places all three windows on one timeline. This example illustrates audio that changes with the type and timing of the visible action, from repeated footsteps to impulsive strikes and an extended skill effect.

\section{Discussion and Limitations}
\label{sec:limitations}

\textbf{Data and model scaling.}
Both models improve with more training data, while Halo maintains an advantage across all evaluated scales. The remaining gaps in NPC contact and long-term memory motivate studying how capacity supports multi-agent dynamics and persistent state. Physics-guided RSI likewise directs data expansion toward missing causal interactions, and continuing this loop can extend collection to rarer contacts, materials, and delayed consequences. Together, these findings support jointly scaling interaction coverage and model capacity. Building on this evidence, future studies across a broader range of model configurations and data mixtures could further clarify how these factors contribute to physical reliability and guide more efficient scaling.

\textbf{Physical reliability under a real-time budget.}
Larger models and longer histories compete with the need for timely feedback. Causal distillation and streaming decoding enable real-time generation, but throughput alone does not capture input-to-output latency. Fewer denoising steps, compressed histories, and lower precision also require evaluation for physical errors that may accumulate during interaction. Future systems could allocate more computation to contacts and uncertain transitions while using cheaper updates elsewhere. The objective is to maximize physical reliability within a specified latency and hardware budget, preserving both state consistency and audiovisual continuity.

\textbf{Persistent state and hybrid dynamics.}
Advancing \textit{Reliable Physical Intelligence} requires representations that carry an action's consequences beyond the current observation. Recurrent latents, object-centric memory, or explicit spatial states could preserve geometry, material properties, and irreversible changes across occlusion and revisits. A complementary paradigm combines learned generation with physical solvers: the model infers scene properties, a solver advances selected dynamics, and a generator renders audiovisual observations. This could enforce contact or conservation constraints where the inferred state is sufficiently accurate. The central question is which variables need explicit representation and which can remain learned, while keeping dynamics and observations consistent.

\textbf{Learning through intervention and interaction.}
Paired interventions from shared initial states could help models learn how outcomes change with actions and transfer these relationships to unfamiliar combinations. Multiview, depth, force, and tactile observations could further constrain hidden physical properties. Extending RSI toward active experimentation would let uncertainty guide the next interaction: collect informative evidence, update the model, and test whether the improvement transfers. This suggests a progression toward world models that learn through purposeful interaction. Such improvement must remain grounded in independent simulator or real-world observations, since agreement among generated trajectories cannot verify their shared assumptions.

\textbf{Evaluation scope and future directions.}
Our benchmarks provide evidence of improved physical and causal consistency across diverse interaction scenarios. Extending this video-based assessment with finer temporal resolution, physical measurements, and real-world tasks would help characterize reliability across a wider range of conditions. Dedicated audiovisual and deployment-level evaluations could further assess synchronization and capability retention. Future studies could also examine counterfactual branches, unfamiliar action--material combinations, and longer-horizon state persistence, progressively connecting benchmark performance with the quality of decisions users and agents make from predicted consequences.

\section{Conclusion}
\label{sec:conclusion}

We presented \textit{ABot-World-0.5}, a family of interactive world models built around the \textit{Chain of Causation}. Each action produces a physical response, and the resulting scene state shapes subsequent interactions. \textit{PhysTracer} expands coverage of these chains, EventAlign aligns event descriptions with their audiovisual intervals, and physics-guided RSI uses recurring failures to guide further data acquisition and training. Iris-5B and Halo-30B instantiate this approach at different model scales and support real-time interaction by combining chunk-wise latent generation via few-step causal distillation with streaming decoding via \textit{FantasyDecoder}. For live language steering, \textit{FantasyEvo} evolves model-specific prompt harnesses offline from rollout feedback to turn concise user instructions and evolving scene context into structured prompts in a single pass.

Our evaluations show that expanding interaction data improves physical consistency across both model configurations. Halo's strong results on the held-out physics benchmark and WBench Navigation, together with real-time audiovisual generation, support a practical path toward interactive worlds with more dependable physical responses.

The broader ambition is to build worlds in which actions have consequences that users can understand, anticipate, and build upon. Such worlds could become shared environments for human exploration and for agents to rehearse decisions, test hypotheses, and learn from outcomes. \textit{ABot-World-0.5} takes a step toward this goal by connecting the learning of physical interactions with their continuous generation. Advancing \textit{Reliable Physical Intelligence} will require extending that connection across longer horizons and unfamiliar conditions, until dependable consequences become a sustained property of the world.

\section{Contributors}

\team{Project Sponsors}
{Mu Xu and Ning Guo.}

\team{Foundation Model Team}
{Fan Jiang\leadfootnotemark, Zhaoxu Sun, Mengchao Wang, Ziyu Zhu, Chiyu Wang, Yunpeng Zhang, Xue Zheng, Wenlin Liu, Yuhong Zhang, Yun Wang, Junfeng Ni, and Mingju Gao.}

\team{Data Team}
{Hongyu Pan\lead, Yilun Chen\lead, Zhongxu Sun, Yandan Yang, Mingchao Sun, Yu Liu, and Yongchang Zhang.}

\team{Benchmark Team}
{Zhicheng Liu\lead, Tingbing Xu, and Jiacheng Sui.}

\team{Engineering Team}
{Junnan Lai\lead, Nianfei Fan, Shufeng Liu, Yuan Liu, and Fei Lu.}

\begingroup
\renewcommand{\thefootnote}{\ensuremath{\dagger}}
\footnotetext{Denotes the Tech Lead of each team.}
\endgroup

\section*{Acknowledgements}

\noindent
We sincerely thank Chengzhen Yu, Chong Sun, Chunnuo Gong, Jian Zhang, Qianwei Wang, and Yu Lei (listed alphabetically by first name) for their invaluable support, insightful feedback, and contributions throughout the development of this project.

%% file: references.bib
@inproceedings{bruce2024genie,
  title     = {Genie: Generative Interactive Environments},
  author    = {Bruce, Jake and Dennis, Michael D. and Edwards, Ashley and Parker-Holder, Jack and Shi, Yuge and Hughes, Edward and Lai, Matthew and Mavalankar, Aditi and Steigerwald, Richie and Apps, Chris and others},
  booktitle = {International Conference on Machine Learning (ICML)},
  year      = {2024}
}

@misc{google2025genie3,
  title        = {{Genie 3}: A New Frontier for World Models},
  author       = {Parker-Holder, Jack and Fruchter, Shlomi},
  year         = {2025},
  howpublished = {\href{https://deepmind.google/blog/genie-3-a-new-frontier-for-world-models/}{Google DeepMind}}
}

@inproceedings{valevski2025gamengen,
  title     = {Diffusion Models Are Real-Time Game Engines},
  author    = {Valevski, Dani and Leviathan, Yaniv and Arar, Moab and Fruchter, Shlomi},
  booktitle = {International Conference on Learning Representations (ICLR)},
  year      = {2025},
  eprint    = {2408.14837},
  archivePrefix = {arXiv},
  primaryClass = {cs.LG},
  url       = {https://arxiv.org/abs/2408.14837}
}

@article{kong2024hunyuanvideo,
  title   = {{HunyuanVideo}: A Systematic Framework for Large Video Generative Models},
  author  = {Kong, Weijie and Tian, Qi and Zhang, Zijian and Min, Rox and Dai, Zuozhuo and Zhou, Jin and Xiong, Jiangfeng and Li, Xin and Wu, Bo and Zhang, Jianwei and others},
  journal = {arXiv preprint arXiv:2412.03603},
  year    = {2024}
}

@article{polyak2024moviegen,
  title   = {{Movie Gen}: A Cast of Media Foundation Models},
  author  = {Polyak, Adam and Zohar, Amit and Brown, Andrew and Tjandra, Andros and Sinha, Animesh and Lee, Ann and Vyas, Apoorv and Shi, Bowen and Ma, Chih-Yao and Chuang, Ching-Yao and others},
  journal = {arXiv preprint arXiv:2410.13720},
  year    = {2024}
}

@article{wan2025wan,
  title   = {Wan: Open and Advanced Large-Scale Video Generative Models},
  author  = {{Team Wan}},
  journal = {arXiv preprint arXiv:2503.20314},
  year    = {2025}
}

@inproceedings{yin2025causvid,
  title     = {From Slow Bidirectional to Fast Autoregressive Video Diffusion Models},
  author    = {Yin, Tianwei and Zhang, Qiang and Zhang, Richard and Freeman, William T. and Durand, Fr{\'e}do and Shechtman, Eli and Huang, Xun},
  booktitle = {Proceedings of the IEEE/CVF Conference on Computer Vision and Pattern Recognition (CVPR)},
  pages     = {22963--22974},
  year      = {2025}
}

@article{huang2025selfforcing,
  title   = {{Self Forcing}: Bridging the Train-Test Gap in Autoregressive Video Diffusion},
  author  = {Huang, Xun and Li, Zhengqi and He, Guande and Zhou, Mingyuan and Shechtman, Eli},
  journal = {arXiv preprint arXiv:2506.08009},
  year    = {2025}
}

@article{lipman2022flow,
  title={Flow matching for generative modeling},
  author={Lipman, Yaron and Chen, Ricky TQ and Ben-Hamu, Heli and Nickel, Maximilian and Le, Matt},
  journal={arXiv preprint arXiv:2210.02747},
  year={2022}
}

@article{liu2022flow,
  title={Flow straight and fast: Learning to generate and transfer data with rectified flow},
  author={Liu, Xingchao and Gong, Chengyue and Liu, Qiang},
  journal={arXiv preprint arXiv:2209.03003},
  year={2022}
}

@inproceedings{zhu2026causalforcing,
  title     = {{Causal Forcing}: Autoregressive Diffusion Distillation Done Right for High-Quality Real-Time Interactive Video Generation},
  author    = {Zhu, Hongzhou and Zhao, Min and He, Guande and Su, Hang and Li, Chongxuan and Zhu, Jun},
  booktitle = {International Conference on Machine Learning (ICML)},
  year      = {2026},
  note      = {arXiv:2602.02214}
}

@inproceedings{chen2026contextforcing,
  title     = {{Context Forcing}: Consistent Autoregressive Video Generation with Long Context},
  author    = {Chen, Shuo and Wei, Cong and Sun, Sun and Shen, Tiancheng and Nie, Ping and Zou, Kai and Zhang, Ge and Yang, Ming-Hsuan and Chen, Wenhu},
  booktitle = {Proceedings of the 43rd International Conference on Machine Learning},
  series    = {Proceedings of Machine Learning Research},
  volume    = {306},
  pages     = {17329--17343},
  year      = {2026},
  url       = {https://proceedings.mlr.press/v306/chen26eu.html}
}

@inproceedings{zhang2024sageattention2,
  title     = {{SageAttention2}: Efficient Attention with Thorough Outlier Smoothing and Per-Thread {INT4} Quantization},
  author    = {Zhang, Jintao and Huang, Haofeng and Zhang, Pengle and Wei, Jia and Zhu, Jun and Chen, Jianfei},
  booktitle = {Proceedings of the 42nd International Conference on Machine Learning},
  series    = {Proceedings of Machine Learning Research},
  volume    = {267},
  pages     = {75097--75119},
  year      = {2025}
}

@misc{jiang2026waymoworld,
  title={The {Waymo World Model}: A New Frontier for Autonomous Driving Simulation},
  author={Jiang, Chiyu Max and Masotto, Xander and Sun, Bo},
  year={2026},
  journal = {Waymo Blog},
  howpublished={\href{https://waymo.com/blog/2026/02/the-waymo-world-model-a-new-frontier-for-autonomous-driving-simulation/}{Waymo Blog}}
}

@misc{wan2025wan22repo,
  title        = {{Wan2.2}: Open and Advanced Large-Scale Video Generative Models},
  author       = {{Team Wan}},
  year         = {2025},
  howpublished = {\href{https://github.com/Wan-Video/Wan2.2}{GitHub repository}}
}

@misc{alibaba2026happyoyster,
  title  = {Alibaba Launches {HappyOyster}, a World Model Product for Real-Time Immersive Creation and Interaction},
  author = {{Alibaba Cloud}},
  year   = {2026},
  howpublished = {\href{https://www.alibabacloud.com/blog/alibaba-launches-happyoyster-a-world-model-product-for-real-time-immersive-creation-and-interaction_603048}{Alibaba Cloud Blog}}
}

@article{wang2026matrixgame3,
  title={{Matrix-Game 3.0}: Real-time and streaming interactive world model with long-horizon memory},
  author={Wang, Zile and Liu, Zexiang and Li, Jiaxing and Huang, Kaichen and Xu, Baixin and Kang, Fei and An, Mengyin and Wang, Peiyu and Jiang, Biao and Wei, Yichen and others},
  journal={arXiv preprint arXiv:2604.08995},
  year={2026}
}

@inproceedings{sun2025worldplay,
  title     = {{WorldPlay}: Towards Long-Term Geometric Consistency for Real-Time Interactive World Modeling},
  author    = {Sun, Wenqiang and Zhang, Haiyu and Wang, Haoyuan and Wu, Junta and Wang, Zehan and Wang, Zhenwei and Wang, Yunhong and Zhang, Jun and Wang, Tengfei and Guo, Chunchao},
  booktitle = {Proceedings of the 43rd International Conference on Machine Learning},
  series    = {Proceedings of Machine Learning Research},
  volume    = {306},
  pages     = {117501--117523},
  year      = {2026},
  url       = {https://proceedings.mlr.press/v306/sun26az.html}
}

@misc{openai2024sora,
  title        = {Video Generation Models as World Simulators},
  author       = {{OpenAI}},
  year         = {2024},
  howpublished = {\href{https://openai.com/index/video-generation-models-as-world-simulators/}{OpenAI}}
}

@article{abotworld0report,
  title   = {{ABot-World-0}: Infinite Interactive World Rollout on a Single Desktop {GPU}},
  author  = {Jiang, Fan and Sun, Zhaoxu and Wang, Mengchao and Zhu, Ziyu and Wang, Chiyu and Zhang, Yunpeng and Liu, Wenlin and Wang, Yun and Zheng, Xue and Sun, Rui and others},
  journal = {arXiv preprint arXiv:2607.19191},
  year    = {2026},
  url     = {https://arxiv.org/abs/2607.19191}
}

@article{ying2026wbench,
  title   = {{WBench}: A Comprehensive Multi-turn Benchmark for Interactive Video World Model Evaluation},
  author  = {Ying, Kaining and Hu, Hengrui and Ren, Siyu and Li, Jiamu and Chen, Fengjiao and Wang, Ziwen and Cao, Xuezhi and Cai, Xunliang and Ding, Henghui},
  journal = {arXiv preprint arXiv:2605.25874},
  year    = {2026},
  url     = {https://arxiv.org/abs/2605.25874}
}

@misc{wbench2026leaderboard,
  title        = {{WBench} Navigation Leaderboard},
  author       = {{WBench Team}},
  year         = {2026},
  howpublished = {\href{https://meituan-longcat.github.io/WBench/\#leaderboard}{WBench project page}},
  note         = {Accessed 1 December 2026}
}

@misc{qwen2026qwen38,
  title        = {{Qwen3.8-27B}},
  author       = {{Qwen Team}},
  year         = {2026},
  howpublished = {\href{https://huggingface.co/Qwen/Qwen3.8-27B}{Hugging Face model card}}
}

@article{ding2026aboter,
  title   = {{ABot-ER}: Unified Embodied Reasoning through Agentic Data-Model Co-Evolution},
  author  = {Ding, Qiuyu and Xu, Heng-Da and Xia, Changda and Shen, Jiajun and Guan, Zihao and Yuan, Zhengchen and Zhang, Jianfang and Yang, Di and Tian, Jiayi and Xu, Yuting and Wang, Fei and Liu, Shiao and Zhang, Wei and Wu, Xiaolong and Tang, Wenbin and Chu, Zedong and Xu, Mu},
  journal = {arXiv preprint arXiv:2610.18355},
  year    = {2026},
  url     = {https://arxiv.org/abs/2610.18355}
}

@article{alayalab2026evoketurbo,
  title   = {{Alaya-EVOKE}: From Linear-Scaling Supervision to Endless World},
  author  = {Yin, Yuanyang and Wang, Gongxuan and Zhan, Yifan and Li, Chuanhao and Zhang, Kaipeng and Zhao, Feng},
  journal = {arXiv preprint arXiv:2608.13546},
  year    = {2026},
  url     = {https://arxiv.org/abs/2608.13546}
}

@article{xgenteam2026jing,
  title   = {Generative World Simulation with {DAO} and {JING}},
  author  = {{XGEN Team} and Cai, Guohao and Che, Haoxuan and Fan, Frank and Huang, Chenran and Huang, Junjia and Jiang, Jiayi and Li, Yanheng and Liu, Leon and Liu, Shaoteng and Liu, Xi and Nie, Feng and Rao, Zhefan and Wang, An and Wang, Hanwen and Yan, Pengxiang and Yu, Jieming and Zha, Qian and Zheng, Wentao},
  journal = {arXiv preprint arXiv:2610.19726},
  year    = {2026},
  url     = {https://arxiv.org/abs/2610.19726}
}

@misc{hadsell2026genie4,
  title        = {{Genie 4}: A New Generation of World Simulation},
  author       = {Hadsell, Raia and Rivas, Diego and Qi, Hang},
  year         = {2026},
  month        = oct,
  howpublished = {\href{https://deepmind.google/blog/genie-4-a-new-generation-of-world-simulation/}{Google DeepMind}}
}

@misc{minimax2026h3,
  title        = {{MiniMax H3}: An Open Model Breaking the Boundaries Between Tasks and Modalities},
  author       = {{MiniMax}},
  year         = {2026},
  month        = jul,
  howpublished = {\href{https://www.minimax.io/blog/minimax-h3}{MiniMax Blog}}
}

@inproceedings{gao2026dreamdojo,
  title     = {{DreamDojo}: A Generalist Robot World Model from Large-Scale Human Videos},
  author    = {Gao, Shenyuan and Liang, William and Zheng, Kaiyuan and Malik, Ayaan Naveed and Ye, Seonghyeon and Yu, Sihyun and Tseng, Wei-Cheng and Dong, Yuzhu and Mo, Kaichun and Lin, Chen-Hsuan and Xiang, Jiannan and Xie, Yuqi and Zheng, Ruijie and Niu, Dantong and Jannaty, Pooya and Gu, Jinwei and Zhang, Jun and Malik, Jitendra and Abbeel, Pieter and Liu, Ming-Yu and Zhu, Yuke and Jang, Joel and Fan, Linxi},
  booktitle = {Proceedings of the 43rd International Conference on Machine Learning},
  series    = {Proceedings of Machine Learning Research},
  volume    = {306},
  pages     = {33340--33366},
  year      = {2026},
  url       = {https://proceedings.mlr.press/v306/gao26q.html}
}

@article{cai2026whatif,
  title   = {{What-If World}: A Causal Benchmark for General World Models in Embodied Scenarios},
  author  = {Cai, Kunlin and Song, Rui and Zhang, Jinghuai and Zhang, Kaiyuan and Bodapati, Pranav and Yu, Alicia and Suya, Fnu and Rostami, Mohammad and Ma, Jiaqi and Tian, Yuan},
  journal = {arXiv preprint arXiv:2605.27589},
  year    = {2026},
  url     = {https://arxiv.org/abs/2605.27589}
}

@article{chen2026h3world,
  title   = {{H3-World}: Turning Language Understanding into World Control},
  author  = {Chen, Danze and Wang, Zeqing and Lin, Ziyue and Yang, Xingyi and Jin, Yeying},
  journal = {arXiv preprint arXiv:2609.01560},
  year    = {2026},
  url     = {https://arxiv.org/abs/2609.01560}
}

@article{chen2026hynomas,
  title   = {{Hy-Nomas}: Towards Free-form Interactive World Generation},
  author  = {Chen, Qiaoling and others},
  journal = {arXiv preprint arXiv:2610.36729},
  year    = {2026},
  url     = {https://arxiv.org/abs/2610.36729}
}

@article{gao2026infiniteworlds,
  title   = {Infinite Worlds with Versatile Interactions},
  author  = {Gao, Zelin and Wang, Qiuyu and Zhu, Jiapeng and Chen, Jingye and Liu, Zichen and Bai, Qingyan and Wang, Jiahao and Yuan, Yufeng and Wang, Hanlin and Lu, Yichong and others},
  journal = {arXiv preprint arXiv:2607.07534},
  year    = {2026},
  url     = {https://arxiv.org/abs/2607.07534}
}

@article{gao2026lastexam,
  title   = {World Models' Last Exam in Physics},
  author  = {Gao, Mingju and Liu, Qingle and Peng, Yuzhao and Lin, Xinjie and Qin, Ziming and Jiang, Zheng and Li, Wenyi and Xiao, Calvin and Zheng, Youjie and Yang, Kaisen and Na, Qinhuai},
  journal = {arXiv preprint arXiv:2610.08791},
  year    = {2026},
  url     = {https://arxiv.org/abs/2610.08791}
}

@article{huang2026solarwm,
  title   = {{SolarWM}: Open Data and Scalable Training for Long-Horizon Video World Models},
  author  = {Huang, Junchao and Fang, Guian and Qian, Shengju and Kong, Xianghao and Zhao, Zhuoran and Huang, Wei and Du, Yihua and Zhang, Zixin and Cui, Justin and Gu, Yuchao and others},
  journal = {arXiv preprint arXiv:2609.02886},
  year    = {2026},
  url     = {https://arxiv.org/abs/2609.02886}
}

@article{lu2026physislang,
  title   = {{Physis-Lang}: Self-Evolving Language as a Physical Representation for Video World Model},
  author  = {Lu, Liming and Ma, Xianzheng and He, Wenkun and Zhan, Guanqi and Zhao, Yilin and Chen, Junyu and Xu, Mengyao and Fan, Jiaojiao and Ge, Wenhang and Gu, Yuchao and others},
  journal = {arXiv preprint arXiv:2609.40358},
  year    = {2026},
  url     = {https://arxiv.org/abs/2609.40358}
}

@article{ma2026strucphysvideo,
  title   = {{StrucPhysVideo}: Learning Physical Dynamics from Structured Captions and Robot Actions},
  author  = {{Awomo-WM Team} and Ma, Enhui and Guo, Kaiwen and Zhang, Tingrui and Song, Wei and Tan, Yingshui and Xu, Jianhua and Zhang, Tong and Yu, Kaicheng},
  journal = {arXiv preprint arXiv:2609.18430},
  year    = {2026},
  url     = {https://arxiv.org/abs/2609.18430}
}

@article{seedance2026seedance2,
  title   = {{Seedance 2.0}: Advancing Video Generation for World Complexity},
  author  = {{Team Seedance} and Chen, De and Chen, Liyang and Chen, Xin and Chen, Ying and Chen, Zhuo and Chen, Zhuowei and Cheng, Feng and Cheng, Tianheng and Cheng, Yufeng and others},
  journal = {arXiv preprint arXiv:2604.14148},
  year    = {2026},
  url     = {https://arxiv.org/abs/2604.14148}
}

@article{zhang2026echowm,
  title   = {{EchoWM}: Open and Enterable Omnimodal World Models},
  author  = {Zhang, Songchun and Li, Yaowei and Zhuang, Junhao and Jin, Weiyang and Wang, Haoyu and Lu, Xin and Sun, Yilang and Zhang, Shiyi and Li, Haoran and Ma, Xiaoxiao and others},
  journal = {arXiv preprint arXiv:2608.23189},
  year    = {2026},
  url     = {https://arxiv.org/abs/2608.23189}
}

@article{zhang2026matrixgame4,
  title   = {{Matrix-Game 4.0}: Harnessing Video Models for Real-Time Playable Game Worlds},
  author  = {Zhang, Jihai and Qian, Runjia and Kong, Kaiqin and Jiang, Biao and Wang, Puyi and Chen, Siru and Li, Tianle and Chen, Guanjie and Wu, Junyi and Chen, Chubin and others},
  journal = {arXiv preprint arXiv:2610.27999},
  year    = {2026},
  url     = {https://arxiv.org/abs/2610.27999}
}

@article{zhao2026phys,
  title   = {Distilling Physical Priors into Streaming World Models},
  author  = {Zhao, Liangliang and Wang, Junying and Yang, Danni and Chang, Yifan and Fu, Bin and Qiao, Yu and Zhou, Bowen and Liu, Yihao},
  journal = {arXiv preprint arXiv:2608.07981},
  year    = {2026},
  url     = {https://arxiv.org/abs/2608.07981}
}

@article{zhou2026astronex,
  title   = {{Astronex-World 1.0}: Real-Time Interactive World Model Foundation},
  author  = {Zhou, Xin and Miao, Cong},
  journal = {arXiv preprint arXiv:2609.20034},
  year    = {2026},
  url     = {https://arxiv.org/abs/2609.20034}
}

@misc{nvidia2026cosmossim,
  title        = {Interactive World Simulation with {Cosmos} for Physical {AI}},
  author       = {{NVIDIA}},
  year         = {2026},
  howpublished = {\href{https://research.nvidia.com/labs/cosmos-lab/cosmos-simulation/technical-report.pdf}{NVIDIA technical report}}
}

@article{chen2026physloop,
  title   = {{PhysLoop}: Harnessing {LLMs}' Physics Awareness for Self-Improving Video Generation Models},
  author  = {Chen, Yuxuan and Li, Xiaojie and Chen, Hao and Ma, Juncheng and Zhang, Kewei and Du, Zhongjing and Wei, Guoqiang and Wang, Fangfang and Dong, Zhen and Dou, Zhiyang and Zhao, Liming and Zeng, Yan and Zhang, Jianwei and Zhou, Daquan},
  journal = {arXiv preprint arXiv:2611.16748},
  year    = {2026},
  url     = {https://arxiv.org/abs/2611.16748}
}

@inproceedings{su2026omniforcing,
  title     = {{OmniForcing}: Unleashing Real-Time Joint Audio-Visual Generation},
  author    = {Su, Yaofeng and Li, Yuming and Xue, Zeyue and Huang, Jie and Fu, Siming and Li, Haoran and Huang, Haoyang and Duan, Nan},
  booktitle = {Computer Vision -- ECCV 2026},
  series    = {Lecture Notes in Computer Science},
  volume    = {17013},
  pages     = {566--584},
  year      = {2026},
  doi       = {10.1007/978-3-032-37271-0_31},
  url       = {https://link.springer.com/chapter/10.1007/978-3-032-37271-0_31}
}

@inproceedings{khan2025dataenvgym,
  title     = {{DataEnvGym}: Data Generation Agents in Teacher Environments with Student Feedback},
  author    = {Khan, Zaid and Stengel-Eskin, Elias and Cho, Jaemin and Bansal, Mohit},
  booktitle = {International Conference on Learning Representations (ICLR)},
  year      = {2025},
  url       = {https://proceedings.iclr.cc/paper_files/paper/2025/hash/846d3ef94d8c1a833a62cff05569c851-Abstract-Conference.html}
}

@article{zweiger2025selfadapting,
  title   = {Self-Adapting Language Models},
  author  = {Zweiger, Adam and Pari, Jyothish and Guo, Han and Aky{\"u}rek, Ekin and Kim, Yoon and Agrawal, Pulkit},
  journal = {arXiv preprint arXiv:2506.10943},
  year    = {2025},
  url     = {https://arxiv.org/abs/2506.10943}
}

@inproceedings{agrawal2026gepa,
  title     = {{GEPA}: Reflective Prompt Evolution Can Outperform Reinforcement Learning},
  author    = {Agrawal, Lakshya A. and Tan, Shangyin and Soylu, Dilara and Ziems, Noah and Khare, Rishi and Opsahl-Ong, Krista and Singhvi, Arnav and Shandilya, Herumb and Ryan, Michael J. and Jiang, Meng and Potts, Christopher and Sen, Koushik and Dimakis, Alex and Stoica, Ion and Klein, Dan and Zaharia, Matei and Khattab, Omar},
  booktitle = {International Conference on Learning Representations (ICLR)},
  year      = {2026},
  url       = {https://proceedings.iclr.cc/paper_files/paper/2026/hash/0e9e708b6f48e14fd0ac29e167413f76-Abstract-Conference.html}
}

@misc{worldlabs2026atlas,
  title        = {{Atlas}: A World Model for Spatial Intelligence},
  author       = {{World Labs}},
  year         = {2026},
  month        = sep,
  howpublished = {\href{https://worldlabs.ai/blog/atlas}{World Labs}}
}

@article{zhu2026onela,
  title={{OneLA}: Learning Many Worlds from Latent Actions},
  author={Zhu, Ziyu and Sun, Zhaoxu and Jiang, Fan and Wang, Chiyu and Ni, Junfeng and Xu, Mu},
  journal={arXiv preprint arXiv:2610.20160},
  year={2026}
}

@article{zhu2026longforcing,
  title={{LongForcing}: Scaling Temporal Manifold Matching for Long-Horizon World Rollout},
  author={Zhu, Ziyu and Sun, Zhaoxu and Jiang, Fan and Wang, Mengchao and Ni, Junfeng and Xu, Ting-Bing and Liu, Zhicheng and Xu, Mu},
  journal={arXiv preprint arXiv:2610.18289},
  year={2026}
}

@article{ni2026gad,
  title={{GAD}: Geometry Attention Distillation for Consistent Video Generation},
  author={Ni, Junfeng and Zhu, Ziyu and Jiang, Fan and Liu, Yu and Wang, Chiyu and Zhang, Jiawei and Sun, Zhaoxu and Xu, Mu and Huang, Siyuan and Chen, Yixin},
  journal={arXiv preprint arXiv:2610.18779},
  year={2026}
}

@article{williams1989learning,
  title={A learning algorithm for continually running fully recurrent neural networks},
  author={Williams, Ronald J and Zipser, David},
  journal={Neural computation},
  volume={1},
  number={2},
  pages={270--280},
  year={1989},
  publisher={MIT Press}
}

@article{fantasyevo2026,
  title   = {{FantasyEvo}: Self-Evolving Harnesses for Physically Faithful Video Generation},
  author  = {Gao, Mingju and Sun, Zhaoxu and Jiang, Fan and Zhu, Ziyu and Wang, Mengchao and Wang, Chiyu and Ding, Qiuyu and Xu, Mu and Tang, Hao},
  journal = {arXiv preprint arXiv:2611.37090},
  year    = {2026},
  url     = {https://arxiv.org/abs/2611.37090}
}
